\documentclass{article}
\usepackage{amssymb}
\usepackage{xcolor}
\usepackage[utf8]{inputenc}
\usepackage{graphicx}
\usepackage{caption}
\usepackage{subcaption}
\usepackage{amsmath, amssymb}
\usepackage{hyperref}
\usepackage{wrapfig}
\usepackage{adjustbox}
\usepackage{makecell}
\usepackage{float}
\usepackage{algorithm}
\usepackage{algorithmic}
\usepackage{multirow}

\usepackage[preprint]{corl_2025}
\usepackage{amsmath,amsfonts,bm}

\def\eqref#1{equation~\ref{#1}}
\def\1{\bm{1}}

\DeclareMathAlphabet{\mathsfit}{\encodingdefault}{\sfdefault}{m}{sl}
\SetMathAlphabet{\mathsfit}{bold}{\encodingdefault}{\sfdefault}{bx}{n}

\title{RoBOReL: Bayes Optimal Offline Meta Reinforcement Learning for Robotic Manipulation}

\author{
  Adi Levy\\
  \And Tal Daniel\\
  \And Orr Krupnik\\
  \And Tom Jurgenson \\
  \And Elisei Shafer \\
  \And Aviv Tamar\\
  \AND \\
  Department of Electrical and Computer Engineering\\
  Technion - Israel Institute of Technology\\ 
  Haifa, Israel\\
  \texttt{adilevy@technion.ac.il} \\
}

\newcommand{\methodname}{RoBOReL}
\newcommand{\methodnamefull}{Robotic BOReL}

\newcommand{\cmmnt}[1]{\ignorespaces}

\begin{document}
\maketitle

%===============================================================================

\begin{abstract}
    Reinforcement learning (RL) on real robots can potentially adapt behavior to changing environment conditions, but is challenging due to the slow process of learning from interactions. While recent progress has been made in learning single tasks, using offline data, demonstrations, or prior knowledge, adapting to multiple possible tasks effectively multiplies the required resources for learning and model selection.
    To address this, we propose an offline framework for real robot Meta RL. By focusing on a (approximately) Bayes-optimal approach, our method learns the fastest adaptation possible, solving new tasks in a handful of attempts. By designing novel data collection and offline policy evaluation techniques, our method allows to collect data \textbf{once}, and select a well-performing policy checkpoint without any additional robot time. We demonstrate promising results in simulation and on a challenging real robot peg insertion task.
    Video rollouts are provided on our project page: \hyperlink{https://sites.google.com/view/roborel/home}{https://sites.google.com/view/roborel/home}. 
    
\end{abstract}

%===============================================================================

\section{Introduction}
    
Reinforcement Learning (RL) can in principle adapt robots to changing tasks and environments, but in practice is too slow to learn from scratch in real time. Meta-RL algorithms \citep{beck2023survey} trains agents to rapidly adapt to new tasks, following a long training process geared towards identifying similarities in a set of training tasks. Meta-RL methods can be classified by the pace of adaptation. 
Among them, 
Bayes-optimal methods \citep{zintgraf2019varibad, choshen2023contrabar} seek the fastest adaptation possible, by approximating the solution of the partially observed Markov decision process (POMDP) underlying the meta-RL problem. 

Online meta-RL methods, including Bayes-optimal approaches, have demonstrated impressive performance in simulated domains \citep{finn2017model, rakelly2019efficient, zintgraf2019varibad} and promising scaling laws \citep{nam2022skill}. However, translating these successes to real robots is challenging due two main factors: (1) every training run requires significant robot time (e.g., weeks), thus a standard development practice involving numerous training runs is not feasible; (2) every checkpoint evaluation also requires robot time, therefore model selection becomes nontrivial. While recent progress in real robot RL reduced robot time for learning single tasks using offline data \citep{kumar2021workflow} and demonstrations \citep{luo2024serl}, the multi-task nature of \textbf{meta-RL effectively multiplies both training time and evaluation time} by at least an order of magnitude.

Offline meta-RL (OMRL) is a promising solution for costly training: data is pre-collected once, and used in all training runs. Recent advancements in OMRL have demonstrated its potential in simulation~\citep{mitchell2021offline, dorfman2021offline, wang2023offline}, and one study \citep{zhao2022offline} demonstrated results on a real robot with a non-Bayes-optimal approach. How exactly to collect the data and how to evaluate the trained models, however, remains unsolved.

In this work we demonstrate the first application of Bayes-optimal OMRL to real-robot learning -- a setting that to the best of our knowledge has not been explored. We propose a recipe for effective data collection, based on the policy replay idea of \citet{dorfman2021offline}, adapted to the real robot setting. For model selection, we note that an effective Bayes-optimal OMRL policy can be composed of a task belief encoder and a belief-conditioned policy. We propose different offline tests for the quality of each component -- based on the conservative Q-learning (CQL) loss \citep{kumar2020conservative} for the policy, and based on a task classification test for the belief. We demonstrate our data collection and model selection recipe in both a simulated and a real-robot setup with a novel and challenging variation of the peg-in-hole task. In both setups, we are able to train successful policies using a \textit{single} data collection run and a \textit{single} policy evaluation.

Our contributions include:

\begin{itemize}
        \item The first demonstration of Bayes-optimal offline meta-RL on two challenging real robot tasks -- peg insertions with an unknown hole position and hole orientation, both with only robot pose information available to the policy.
        \item A recipe for offline meta-RL, including techniques for data collection and offline model selection per component.
        \item Our learned meta-policy adapts significantly faster at test time than the previous state-of-the-art (solves a task in 1-2 episodes vs. 5
        episodes at least in previous work).
    \end{itemize}

%===============================================================================

\section{Related Work}
\label{sec:relatedwork}
	\paragraph{Single-Task Robotic RL:}
    Recent work has shown that reinforcement learning can be made practical for real robots in single-task settings.
    \citet{kumar2021workflow} introduced a workflow for offline robotic RL, which provides a principled approach to applying offline conservative RL methods to real robots. By introducing evaluation metrics and model selection techniques, they enable robust policy learning without costly on-robot validation. Similarly, SERL \citep{luo2024serl} presents a software suite for sample-efficient real-world robot learning, demonstrating complex manipulation skills within tens of minutes of training. World-model approaches such as DayDreamer \citep{wu2023daydreamer} accelerate learning by imagining rollouts from a learned dynamics model and show adaptation of single task learning on real robots within a single hour. Recent advances in fine-tuning large vision-language-action (VLA) models (e.g., \citep{zitkovich2023rt, driess2023palm}) show how generalist pretrained models can be adapted to robotics. These frameworks significantly reduce the robot time needed to master single tasks, but they remain limited in scope: adapting to multiple tasks either requires retraining or extensive fine-tuning. In contrast, our work addresses the multi-task setting directly, seeking Bayes-optimal adaptation across tasks.
    
    \paragraph{Meta-Reinforcement Learning:}
    Meta-RL enables agents to rapidly adapt to new tasks by utilizing prior experience \citep{beck2023survey}. \citet{finn2017model} introduced a gradient-based meta-learning framework. 
    \citet{duan2016rl} explored recurrent neural networks for meta-RL, encoding task information within the network's hidden state.  \citet{rakelly2019efficient} suggested to infer the task from observed interactions and used posterior sampling to adapt the policy at test time. \citet{zintgraf2019varibad} extended this idea by using variational inference to estimate task distributions.
    These methods require online data collection, making them less suitable for data-constrained environments, though attempts were made to avoid this issue by training in simulation and adapting the policy directly to real-robot settings \citep{schoettler2020meta}. Here, we consider training only on the real robot in an offline manner (with no additional task interaction). 
    \paragraph{Offline Meta-RL}
    Offline meta-RL (OMRL) 
    inherits the challenges of offline RL where a major one is \textit{distribution shift} (see Sec.~\ref{par:background_ORL}).
    Various methods have been proposed to address this issue, relying on constraining training to the recorded dataset either explicitly \citep{kumar2020conservative, fujimoto2019off} or implicitly \citep{nair2020awac}.
    
    Existing OMRL methods can be broadly categorized into two. \textit{Posterior sampling} methods \citep{zhao2022offline, li2020focal, li2021provably, lee2023supervised}
    infer a task embedding from data to parameterize a distribution over tasks and sample from this distribution to guide adaptation.
    On the other hand, \textit{Bayes-optimal} methods \citep{dorfman2021offline}
    use the inferred embedding directly, without sampling, to optimize behavior under task uncertainty.
    In the posterior sampling category \citet{li2020focal} proposed a fully offline meta-RL approach based on an offline adaptation of PEARL \citep{rakelly2019efficient}. \citet{lee2023supervised} demonstrated OMRL behavior by pretraining a model in a self-supervised manner and inferring the optimal action directly from context and current state. In contrast, \citet{dorfman2021offline} use a Bayes-optimal approach to show promising results in simulation environments.  
    These approaches all focus on simple reward-varying tasks, while in our work environments are contact rich and have dynamics functions varying between tasks. 
    We expand on \citet{dorfman2021offline} with heuristic definitions and requirements for data collection, belief model evaluation and selection, 
    along with solutions to additional challenges introduced by real-robot implementation.
    
    Several previous OMRL works on robotic peg insertion use \textit{posterior sampling} methods.
    \citet{zhao2022offline} apply an offline adaptation of
    PEARL~\citep{rakelly2019efficient} and show results with as little as a few minutes of adaptation.
    However, this requires a number of recorded demonstrations \emph{from the test task} to infer the context, while our method does not require additional demonstrations beyond the training dataset. \citet{shokry2024context} alleviate the need for demonstrations by improving the encoded task-related context but add a limiting domain-specific metric.
    \citet{nair2023learning} use additional fine-tuning after offline training to adapt to novel tasks, requiring a significantly longer adaptation period.

    A summary of the comparison between the aforementioned methods is provided in \autoref{tab:method_compare}.

    \begin{table}[h]
        \centering
        \caption{Comparison between different Meta-RL, OMRL and robotic implementations of OMRL for peg insertion, highlighting our contributions: fast adaptation period, Bayes-optimal approach and real-robot implementation. We refer to the review by \citet{shen2023review} for more detailed information on robotic peg insertion.
        }
        \label{tab:method_compare}
        \medskip
        \begin{small}
            \begin{adjustbox}{width=\textwidth,center=\textwidth}
                \begin{tabular}{l | c | c | c | c | c}
                Method & Online/Offline & Bayes-Optimal & \makecell{Real Robot\\ Implementation} & \makecell{Number of\\Precollected Rollouts} & \makecell{Adaptation\\ Rollouts} \\
                \hline
                VariBAD \citep{zintgraf2019varibad} & Online & \checkmark & $\times$ & - & -\\
                PEARL \citep{rakelly2019efficient} & Online & $\times$ & $\times$ & - & -\\
                PEARL + sim2real \citep{schoettler2020meta} & Online & $\times$ & $\checkmark$ & 0 & \(\geq6\)\\
                \hline
                FOCAL/FOCAL++ \citep{li2020focal,li2021provably} & Offline & $\times$ & $\times$ & - & -\\
                DPT \citep{lee2023supervised} & Offline & $\times$ & $\times$ & - & -\\
                BOReL \citep{dorfman2021offline} & Offline & \checkmark & $\times$ & - & -\\
                ODA \citep{zhao2022offline} & Offline & $\times$ & \checkmark & 20 & \(\geq20\)\\
                LOTJ \citep{nair2023learning} & Offline & $\times$ & \checkmark & 0 & 200\\
                MP \citep{shokry2024context} & Offline & $\times$ & \checkmark & 0 & \(\geq5\)\\
                Robotic BOReL (Ours) & Offline & \checkmark & \checkmark & 0 & \(\leq2\)
                \end{tabular}
            \end{adjustbox}
        \end{small}
    \end{table}
    
%===============================================================================

\section{Background}
\label{sec:background}
    A Markov Decision Process (MDP) is defined by the tuple \( (\mathcal{S}, \mathcal{A}, P, r, \gamma) \), where \( \mathcal{S} \) is the state space, \( \mathcal{A} \) is the action space, \( P(s' | s, a) \) is the transition probability function, \( r(s, a) \) is the reward function, and \( \gamma \in [0,1] \) is the discount factor. The objective of reinforcement learning is to find an optimal policy \( \pi(a | s) \) that maximizes the expected cumulative discounted return:
    $J(\pi) = \mathbb{E}\left[\sum_{t=0}^{\infty} \gamma^t r(s_t, a_t) \mid s_0 = s, a_t \sim \pi(s_t), s_{t+1} \sim P(\cdot|s_t, a_t)\right]$.
    
    \textbf{Offline RL} \space\space
    \label{par:background_ORL}
    Offline RL trains a policy from a fixed dataset \( \mathcal{D} = \{(s, a, r, s')\} \) without further environment interaction. A central challenge in offline RL is \textit{distribution shift} -- the agent has no knowledge of actions and states unseen in the data. As a result, actions underrepresented in the dataset can lead to inaccurate Q-value estimates and poor performance.
    In actor-critic off-policy RL methods \citep{lillicrap2015continuous,haarnoja2018soft}
    the critic is trained to estimate the Q-function using a Bellman backup objective: 
    \(
    \min_{Q} \; \mathbb{E}_{(s, a, r, s') \sim \mathcal{D}} \left[ \left( Q(s, a) - \left( r + \gamma \mathbb{E}_{a' \sim \pi_{\psi}(\cdot|s')} [Q_{\bar{\omega}}(s', a')] \right) \right)^2 \right],
    \)
    where \( Q_{\bar{\omega}} \) is a target Q-network and \( \pi_{\psi} \) is a parameterized actor. The actor is trained to maximize the learned Q-function \( \max_{\psi} \; \mathbb{E}_{s \sim \mathcal{D}} \left[ Q_{\omega}(s, \pi_{\psi}(s)) \right].\)
    However, in the offline setting, directly optimizing Q-values can lead to overestimation for out-of-distribution (OOD) actions. To address this, Conservative Q-Learning (CQL) \citep{kumar2020conservative} adds a regularization term penalizing Q-values for OOD actions:
    \[
    \mathcal{L}_{\text{CQL}} = \alpha' \; \mathbb{E}_{s \sim \mathcal{D}} \left[ \log \sum_{a} \exp(Q_{\omega}(s, a)) - \mathbb{E}_{a \sim \hat{\pi}_{\beta}(a|s)} [Q_{\omega}(s, a)] \right],
    \]
    where \( \hat{\pi}_{\beta}(a|s) \) is the behavior policy estimated from the data, and \( \alpha' \) controls the strength of the penalty. During training, \(\alpha'\) is tuned via Lagrangian Dual Optimization where \(\alpha'\) is the dual variable adjusted to enforce the constraint:
    \begin{align*}
    \mathcal{L}(\omega, \alpha) = & \ \mathbb{E}_{(s,a)\sim \mathcal{D}} \left[ \left(Q_\omega(s,a) - 
    \mathcal{B}^\pi Q_{\bar{\omega}}(s,a) \right)^2 \right]
    + \alpha' \cdot \left( 
    \frac{1}{\alpha'}\mathcal{L}_{\text{CQL}} - \tau \right) .
    \end{align*}
    \(\tau\) is a predefined threshold determining the right level of conservatism and \(\mathcal{B}^\pi\) is the Bellman operator. This encourages lower Q-values for unseen actions, improving stability in the offline setting.
    
    \textbf{Meta-RL} \space\space 
    In meta-RL, tasks are sampled from a distribution \( p(\mathcal{M}) \), where each task \( \mathcal{M}_i = (\mathcal{S}, \mathcal{A}, P_i, r_i, \gamma) \) is an MDP with distinct transition and reward functions. Instead of optimizing a policy for a single environment, meta-RL trains a meta-policy \( \pi(a | s, c) \) conditioned on some form of context \( c \) collected from the environment.
    Variational meta-RL methods, specifically VariBAD~\citep{zintgraf2019varibad}, which our work follows, use an inferred latent task variable \( z \) estimated from past experience using a variational posterior \( q(z | c) \), where \( c = \{(s_t, a_t, r_t, s_{t+1})\}_{t=0}^T \) is a trajectory in the environment. 
    
    \textbf{Offline meta-RL}, as an extension of meta-RL, introduces the use of offline datasets instead of continuous sampling from multiple environments, allowing for safer and more practical training. These datasets are generally formulated as \( \mathcal{D} = \{\{(s_j, a_j, r_j, s'_j)\}_{j=1}^{M_i} | i=1,...,N\} \) where \(M_i\) is the number of transitions collected from task $\mathcal{M}_i$, and \(N\) is the number of training tasks. 
    
    \textbf{Bayesian Offline Reinforcement Learning (BOReL)} \space\space 
    Noting that the meta-RL problem can be formulated as a partially observed MDP (POMDP), 
    also known as a Bayes-adaptive MDP (BAMDP), Bayes-optimal meta-RL methods seek an approximately optimal  policy for this POMDP~\cite{zintgraf2019varibad}. Importantly, the optimal BAMDP policy is, by definition, the fastest adaptation policy for the meta-RL problem. A BAMDP is defined as
    $B = (\mathcal{S}^+, \mathcal{A}, \mathcal{M}, P^+, R^+, \gamma, b_0)$, wherein the agent maintains a \emph{belief} $b \in \mathcal{B}$ over MDP parameters given past observations \( b(\mathcal{M}) = p(\mathcal{M} \mid \tau_t), \) where \( \tau_t = \{(s_k, a_k, r_k, s_{k+1})\}_{k=0}^{t} \), and the state space
    $\mathcal{S}^+ = \mathcal{S} \times \mathcal{B}$ augments the original state $s$ with the belief $b$. The 
    belief \( b_t \) is updated using Bayes' rule \( b_{t+1}(\mathcal{M}) \propto P(s_{t+1}, r_{t+1} \mid s_t, a_t, \mathcal{M}) b_t(\mathcal{M}). \)
    The reward and transition functions are the expected reward and next state conditioned on the belief, 
    $
    R^+(s^+, a) = \mathbb{E}_{b}[r(s, a)],
    $ and $P^+(s', b' | s^+, a) = \mathbb{E}_{b}[\textbf{1}(s_{t+1} = s', b_{t+1} = b')|s_t = s,a_t = a]$. One can also define an action-value function over the augmented state space:
    $
    Q^*(s^+, a) = \mathbb{E} \left[ R^+(s^+, a) + \gamma \max_{a'} Q^*(s^+_{t+1}, a') \right]
    $, and this serves as basis for solving the BAMDP using offline RL algorithms~\cite{dorfman2021offline}.
    \citet{dorfman2021offline} approximate the belief using the encoder of a variational autoencoder (VAE) trained on the offline data to predict a complete trajectory given $\tau_t$.
    One challenge noted by \citet{dorfman2021offline} is to identify the MDP when the offline data does not include differentiating transitions. They term this problem \emph{MDP ambiguity}, and to mitigate it, 
    they apply \textit{policy replay}, wherein additional data is collected from each training task $\mathcal{M}_i$ by using the data-collection policy of a different task $\mathcal{M}_j$ (see Sec.~\ref{subsec:method_data_collection}).
    
%===============================================================================

\section{\methodname: A Recipe for Offline Meta-RL on Real Robots}
\label{sec:method}
\begin{figure}[t]
    \centering
    \includegraphics[width=\linewidth]{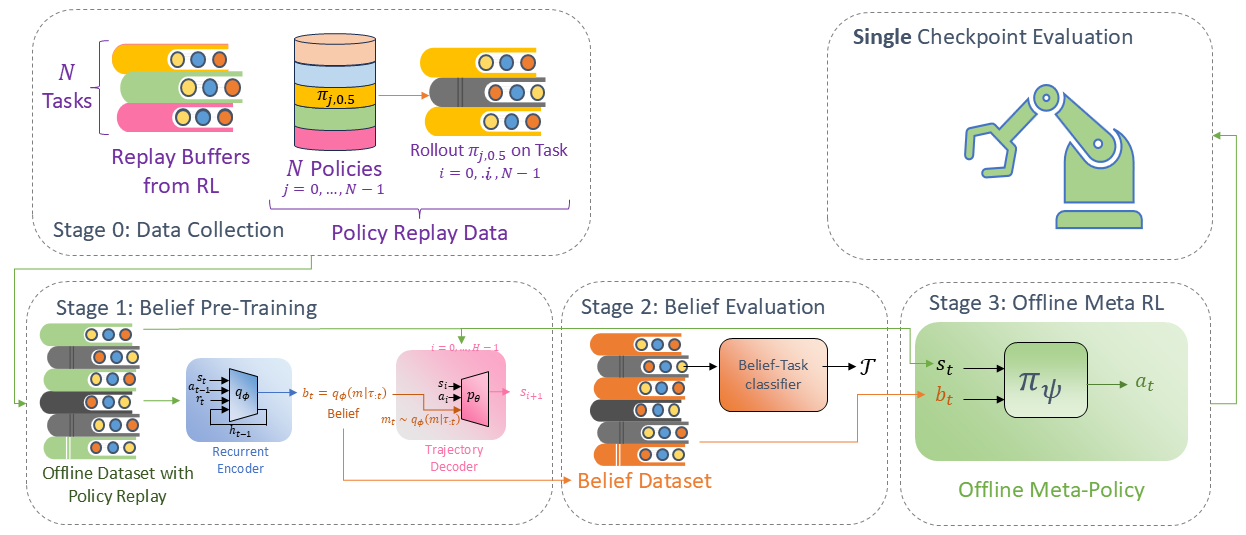}
    \caption{Robotic BOReL overview.
    \textbf{Stage 0: Data Collection:} We construct a diverse dataset using two sources: (1) \textit{Policy replay} (see Sec.~\ref{subsec:method_data_collection}), which captures cross-task dynamics and transition ambiguities to aid belief learning ($\pi_{j, 0.5}$ indicates a policy with 50\% success rate on task $j$); and (2) \textit{Replay buffers from single-task RL}, which provide successful examples of task-specific behavior.
    \textbf{Stage 1: Belief Pre-Training:} Using the collected trajectories, we pre-train a VAE-based belief model to encode partial trajectories into latent task representations. 
    \textbf{Stage 2: Belief Evaluation:} The belief model is evaluated and selected for use after passing a classification threshold.
    \textbf{Stage 3: Meta-Policy Training:} The belief model is used to condition a meta-policy, which is trained offline using CQL. Only a single checkpoint is then selected for evaluation on the real robot.
    }
    \label{fig:roboborel_arch}
    \end{figure}

    In this section, we outline the key challenges involved in implementing offline meta-RL (and specifically BOReL~\citep{dorfman2021offline}) on real robotic platforms. 
    A major hurdle is that policy evaluation on real robots is time-consuming and costly. To address this, 
    we follow and improve on the guidelines proposed by \citet{kumar2021workflow} for policy selection as well as address the belief encoder offline evaluation  method. We also define a data collection process that ensures well-distributed data during training.
    We integrate these components into a practical and reproducible recipe, which we refer to as \methodname\ (\methodnamefull). An illustrated overview is provided in Figure~\ref{fig:roboborel_arch}, and the full workflow is detailed in Alg.~\ref{alg:roborel} (\autoref{appendix:roborel_algo}).

    \vspace{-0.5em}
    \subsection{Stage 0: Data Collection}
    \label{subsec:method_data_collection}

\begin{wrapfigure}{R}{0.25\textwidth}
        \begin{subfigure}[]{0.25\textwidth}
             \centering
             \includegraphics[width=\textwidth]{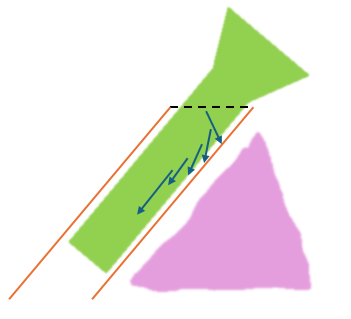}
        \end{subfigure}
        \caption{
        MDP ambiguity example: 
        data with only successful trajectories cannot inform the model that the hole is at a certain angle; collisions are informative of the task parameters.}
        \label{fig:hole_geometry_overlay}
        \vspace{-2.5em}
    \end{wrapfigure}

    A key question raised by \citet{dorfman2021offline} is how to collect and structure trajectories for training the belief model.
    Crucially, the collected data must contain sufficient information to allow the belief model to infer the underlying task associated with each trajectory. As an illustrative example, consider the peg insertion domain, where each task is defined by the orientation of the hole (see \autoref{fig:hole_geometry_overlay}). If the dataset contains only successful insertions, the agent receives no indication that certain actions are incompatible with specific hole orientations -- whereas failed actions can, in fact, provide valuable information about the underlying task.
    This issue, termed \emph{MDP ambiguity} \citep{dorfman2021offline}, highlights the importance of including both successful and failed attempts in the training data.

    How to collect a single dataset that is diverse enough to avoid MDP ambiguity, and how to effectively use it to train the belief model and meta-agent, remains an open question. In this work, we propose to combine two complementary sources of trajectories: replay buffers from single-task RL training and replay data from policy executions, referred to as \textit{policy replay}~\citep{dorfman2021offline}. Policy replay involves executing a policy trained on task $j$ in a different MDP $\mathcal{M}_i$, allowing the belief model to observe characteristic ``failures'' which provide informative signals for task inference. 
    
    Following common practice in robotic manipulation, we assume each task can be solved within $H$ time steps; after which, the robot is reset to its initial position and the attempt is repeated.\footnote{In our experiment we designed a suitable reset controller; in general the reset can be learned~\citep{eysenbach2018leave}.} 
    Each $H$-step episode is termed a \textit{sub-trajectory}, and we aim to meta-learn a policy that solves the task in at most $k$ sub-trajectories. Therefore, following \citet{dorfman2021offline}, our data for training the belief model uses trajectories of length \(k \times H\) from each training MDP 
    (for the peg-insertion task with different angles, we find that $k=2$ suffices). 
    We focus on the episodic setting since it allows for a simple data collection recipe. Alternatively, collecting data from one long episode would require the trajectory to contain both an exploration part and an exploitation part, which is more difficult to design. We remark that our learned, multi-episode behavior can be seen as one long trajectory that both explores and exploits.
    Next, we explain how to implement policy replay for collecting data that avoids MDP ambiguity. Specifically, we describe how each one of the $k$ sub-trajectories is collected. 

\begin{wrapfigure}{R}{0.3\textwidth}
        \centering
        \begin{subfigure}[h]{0.3\textwidth}
             \centering
             \includegraphics[width=\textwidth]{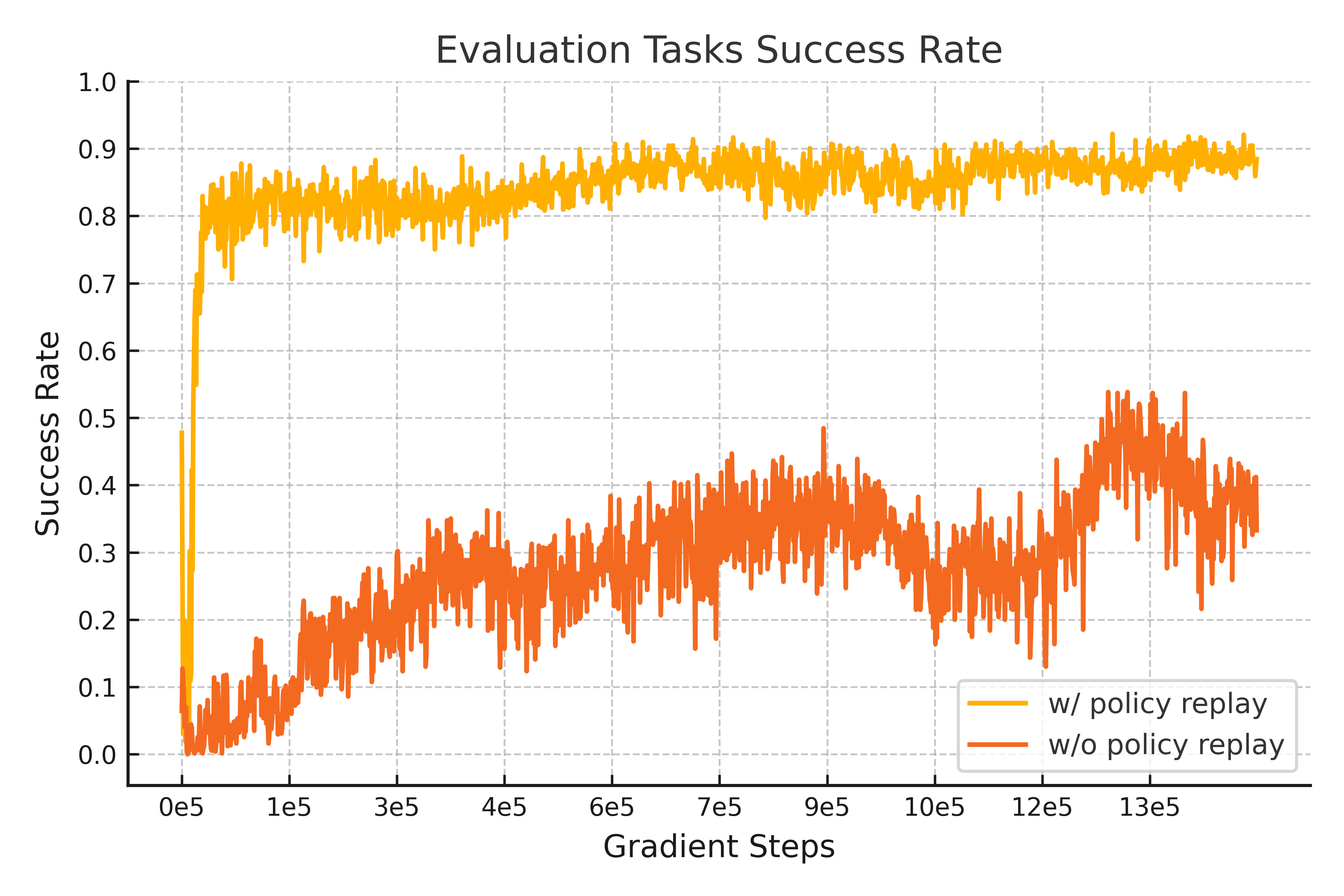}
        \end{subfigure}
        \caption{Success rate over 2 episodes averaged over 150 test tasks in simulation. Removing policy replay data (orange) the VAE cannot discern between tasks, and the policy cannot quickly adapt to the different transition functions.}
        \label{fig:policy_replay_ablation}
    \end{wrapfigure}

    \textbf{First $k-1$ Sub-Trajectories: Policy Replay for Transition Disambiguation} \space\space
    \label{par:method_policy_replay}
    In \textit{policy replay} (see \autoref{fig:roboborel_arch}, and  Alg.~\ref{algo:policy_replay} in \autoref{appendix:roborel_algo}), the purpose of the first $k-1$ sub-trajectories is to perform actions that help identify the current task by taking exploratory actions around and within the goal area. 
    To collect relevant data, we perform cross-task execution: a policy trained on task $j$, denoted $\pi_j$, is executed in a different MDP $\mathcal{M}_i$. The resulting trajectories naturally include transitions revealing differences in task dynamics, since actions from $\pi_j$ may lead to unexpected outcomes in $\mathcal{M}_i$.
    However, this approach does not guarantee sufficiently exploratory behavior. To encourage it, we employ intermediate policies 
    denoted $\pi_{i, p_2}$, where $p_2$ represents the average success rate of the policy on task $i$. We select policies with success rates in the range \(40\% \leq p_2 \leq 50\%\), which we find strikes a balance between goal-directed behavior and exploration. We investigate the role of policy replay and find it to be essential for performance: omitting it leads to a significant degradation in downstream task success (see \autoref{fig:policy_replay_ablation} and \autoref{appendix:policy_replay_ablation} for further analysis).

    \textbf{Last Sub-Trajectory: Goal-Directed Training Rollouts} \space\space
    \label{par:method_init_data_collection}
    The goal of the second sub-trajectory is to provide meaningful examples of successful behavior while maintaining task and action diversity. To achieve this, we apply standard online RL separately to each task, collecting data until two criteria are met: (1) at least 1000 episodes are gathered, and (2) the proportion of successful rollouts exceeds a predefined threshold. Empirically, we find that a threshold of 35\% is sufficient; in contrast, using a lower threshold (e.g., 2--10\%) leads to significantly worse performance. We further analyze the effect of this success-rate threshold in \autoref{appendix:total_success_rate}.

    \subsection{Stage 1: Belief Pre-Training}
    \label{subsec:belief_pretrain}
    Given a diverse offline dataset of trajectories collected across multiple tasks (as described in Sec.~\ref{subsec:method_data_collection}), we pre-train a belief model following the approach of \citet{dorfman2021offline}. Specifically, we train a variational autoencoder (VAE) to model the posterior over tasks based on partial trajectories. At each time step \( t \), the VAE is trained to reconstruct the full trajectory \( \tau = (s_0, s_1, \ldots, s_{k \times H-1}) \) given the partial trajectory \( \tau_t = (s_0, a_0, \ldots, s_t) \).
    This process is illustrated in Stage 1 of Fig.~\ref{fig:roboborel_arch}.
    The VAE includes a recurrent encoder that produces the parameters of a latent distribution \( q_\phi(m_t \mid \tau_t) \), such as the mean and log-variance for a Gaussian latent variable, or logits for a categorical distribution.
    As these distribution parameters approximate the belief, we denote them \( b_t \). 
    The belief \( b_t \) is passed as input to the meta-policy, allowing it to rapidly adapt to the current task using only the observed partial trajectory. 
    \subsection{Stage 2: Belief Evaluation}
    \label{subsec:belief_eval}
    While our implementation largely follows BOReL~\citep{dorfman2021offline}, we 
    recognize that each domain has its own set of ideal hyperparameters that optimizes belief encoding performance. We therefore focus on methods for evaluating this encoding offline before training the meta agent to both guarantee proper belief estimation at test time, and remove possible causes for failure when training the meta agent.\\
    To avoid expensive training and evaluation of a full meta-policy for each pre-trained belief model, we propose a
    quantitative method to assess the utility of the belief distribution learned by the VAE. Since the belief is intended to capture task identity, a key property we evaluate is the \textit{separability} of task embeddings in the latent space.
    Working in an offline setting, we can utilize labeled trajectories (i.e., ground-truth task IDs), which we leverage for evaluation (note that these labels are not used during VAE training, which remains fully unsupervised). 
    We begin by encoding the belief for each transition in our dataset and curate a belief dataset. We follow this up by using this dataset to train a single hidden layer NN classifier that is trained to predict the task identifier from the encoded belief. During training, we track the accuracy of this classifier. We find that a higher accuracy score, corresponding to better belief separation,  facilitates better meta-agent training and performance.
    We provide explanations on the particular thresholds and values of accuracy we found relevant for well-performing belief models and examples of the results in \autoref{fig:tsne_comparisson} and \autoref{appendix:belief_eval}.
    
    \subsection{Stage 3: Robotic Meta-Policy Training and Single Checkpoint Evaluation}
    \label{subsec:method_meta_policy_eval}
    With a pre-trained belief model in place, we train the meta-policy following the BOReL framework~\citep{dorfman2021offline}. At this stage, our primary challenge is to design an efficient policy evaluation strategy.
    
    \begin{wrapfigure}{R}{0.35\textwidth}
        \centering
        \includegraphics[width=0.35\textwidth]{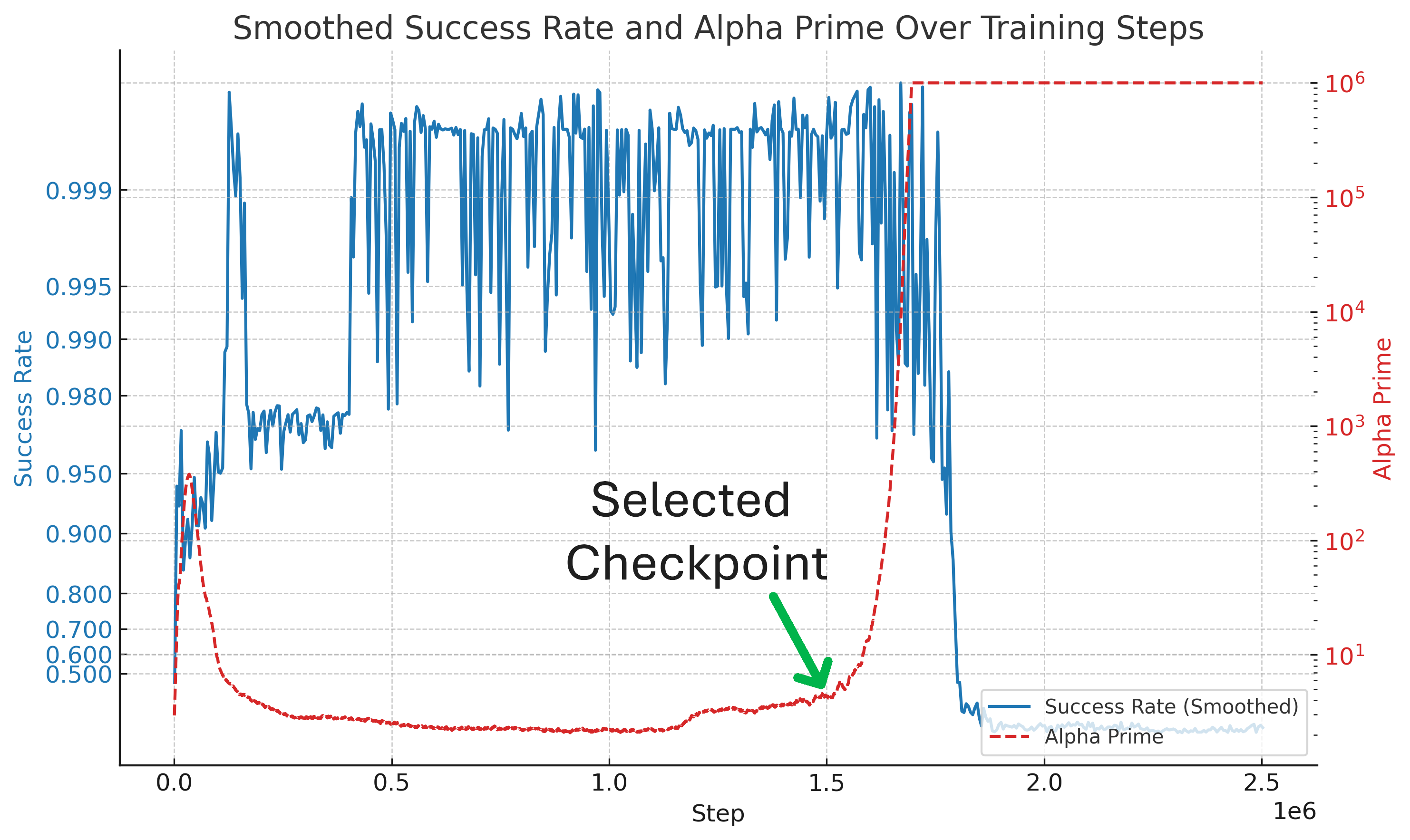}
        \caption{\(\alpha'\) example, performance begins to degrade (success rate, blue) once the weighting coefficient (red) leaves the optimal range. }
        \label{fig:alpha_prime}
     \end{wrapfigure}
    
    In simulation, it is common practice to select the checkpoint with the highest evaluation return by rolling out policies across multiple tasks in parallel. However, this strategy is impractical on physical robots due to safety and time constraints.
    In our real-robot setup, evaluating a single policy across both training and test tasks takes approximately two hours, which often exceeds the time required to train the policy itself. This makes exhaustive evaluation of multiple checkpoints infeasible.

    Instead of evaluating policies at every checkpoint, we adopt a more practical strategy by following and expanding on the guidelines presented by \citet{kumar2021workflow}: we train the policy for a large number of gradient steps, well beyond the onset of overfitting, and save checkpoints at regular intervals. We then select the first checkpoint before signs of overfitting appear in the training logs. Empirically, we observe that the first reliable indicator of overfitting is the divergence of the regularization weight \(\alpha'\) (when it is tuned during training) in CQL~\citep{kumar2020conservative}. Significant growth of \(\alpha'\) typically signals the onset of overfitting as it implies over-estimation of Q-values, as demonstrated in \autoref{fig:alpha_prime}. When \(\alpha'\) is not tuned during training we follow the guidelines in \citet{kumar2021workflow} to find the overfitting point. We then select the last checkpoint prior to the overfitting point for final evaluation.

%===============================================================================
\section{Experiments}
\label{sec:result}
    Our experiments are designed to answer the following questions: 
    (1) Can Bayesian OMRL be effectively applied in a real-world robotic setting? (2) Can we successfully train an OMRL policy from a single dataset collected before training? (3) How well does a \methodname\ agent adapt to various tasks from the task distribution? (4) How do the individual components of \methodname\ contribute to its overall performance?
    This section details our experiments, evaluations, and results. 
    We focus on a variation of the peg insertion problem in which the peg starts at the top of the hole but the hole \textit{orientation} is unobserved. This challenging variation requires gathering information about the hole orientation from interaction. It also cannot be solved using only axis-parallel motions, as in prior work \citep{zhao2022offline, shokry2024context}.
    While our focus in this work is real-world application of OMRL,
    we first validate our design choices using simulated environments with similar physical characteristics in Section~\ref{subsec:sim}. We follow up with real-robot results in Section~\ref{subsec:real}.
    
    \subsection{Simulation Experiments}
    \label{subsec:sim}
    
    While there have been several prior studies of OMRL in simulation, we observe that prior benchmarks either focus on tasks with similar dynamics but different rewards \citep{dorfman2021offline, li2020focal}, or tasks with varying dynamics but a state space that is similarly covered in all tasks \citep{zhao2022offline, shokry2024context}. In contrast, in each task of our peg insertion problem the agent must reach 
    an area of the state space that is not necessarily reachable in other tasks (see \autoref{fig:hole_geometry_overlay}).
    Therefore, we carry out experiments in a custom-built peg-insertion environment using MuJoCo \citep{todorov2012mujoco} to simulate these characteristics.
    We use our simulation experiments to validate design choices described in Sec.~\ref{sec:method}, namely successful rollout threshold values, evaluation checkpoint selection, and belief quality assessment.
    We defer details of our simulated experiments, along with results, to \autoref{appendix:sim_exps}.
    
\subsection{Real Robot Experiments}
\label{subsec:real}

In the real robot experiments we focus on a peg in a hole task where the hole orientation is unknown. This domain has very different dynamics between tasks, with trajectories that cover disjoint areas of the state space. We now describe the task setup and proceed with \methodname\ results.
    
    \begin{figure}
        \hspace{6em}
         \begin{subfigure}[h]{0.2\textwidth}
             \begin{subfigure}[]{0.27\textwidth}
                 \centering
                 \includegraphics[height=3.5cm]{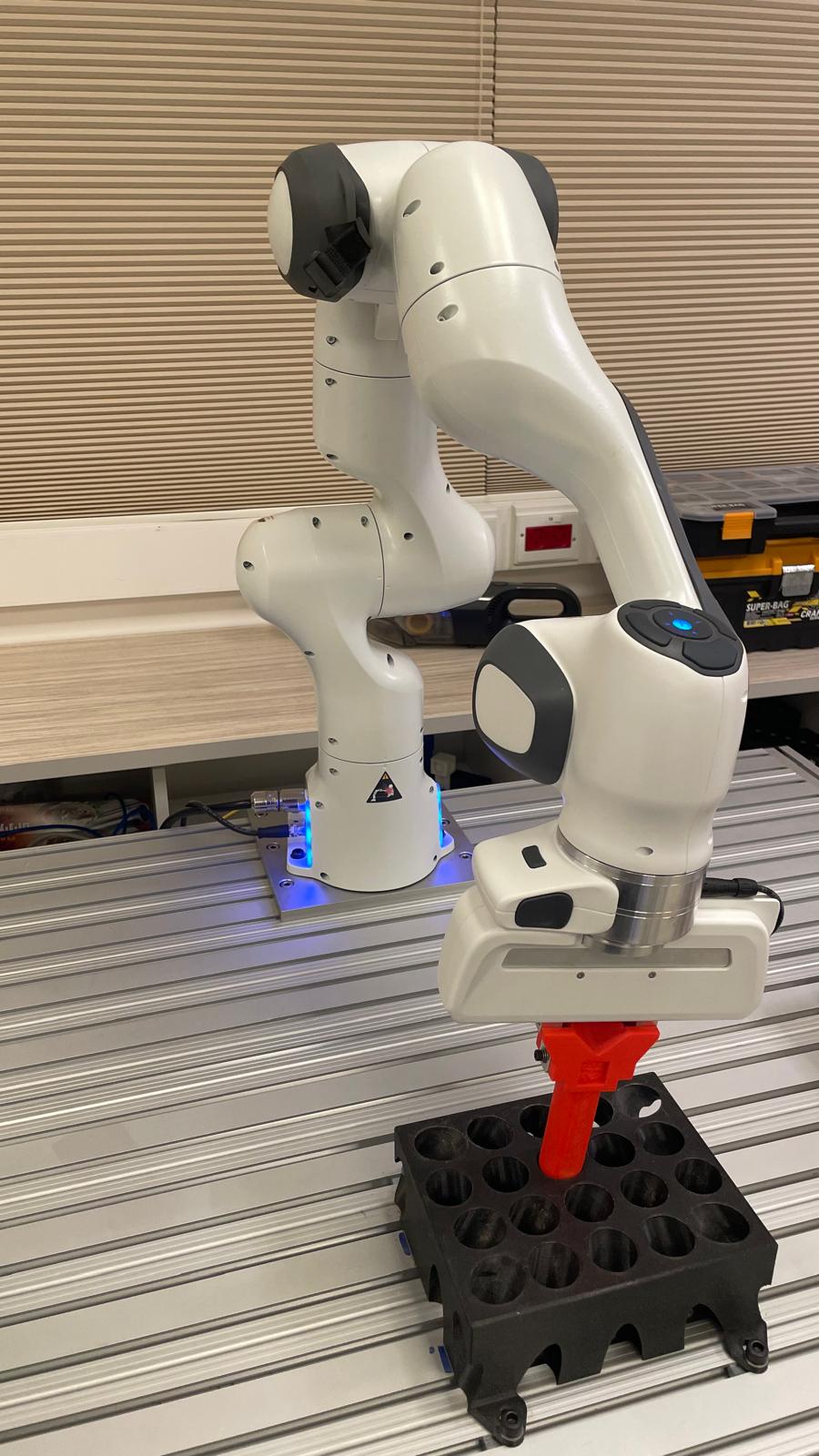}
                 \label{fig:robot_full}
             \end{subfigure}
             \hfill
             \begin{subfigure}[]{0.27\textwidth}
                 \centering
                 \includegraphics[width=3.5cm, angle=90]{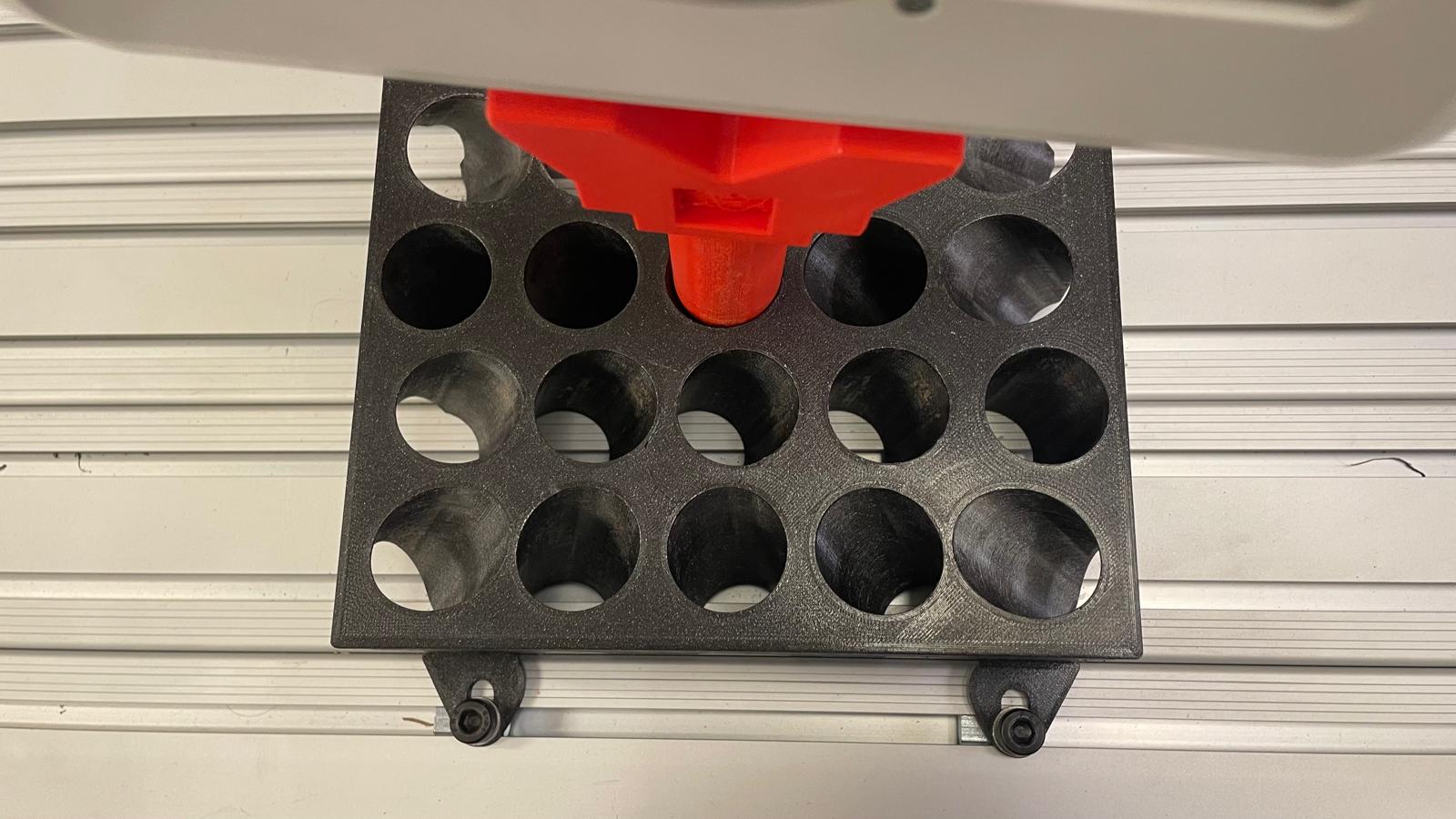}
                 \label{fig:robot_zoom}
             \end{subfigure}
         \end{subfigure}
         \hspace{5em}
         \begin{subfigure}[h]{0.4\textwidth}
             \centering
             \includegraphics[width=\textwidth]{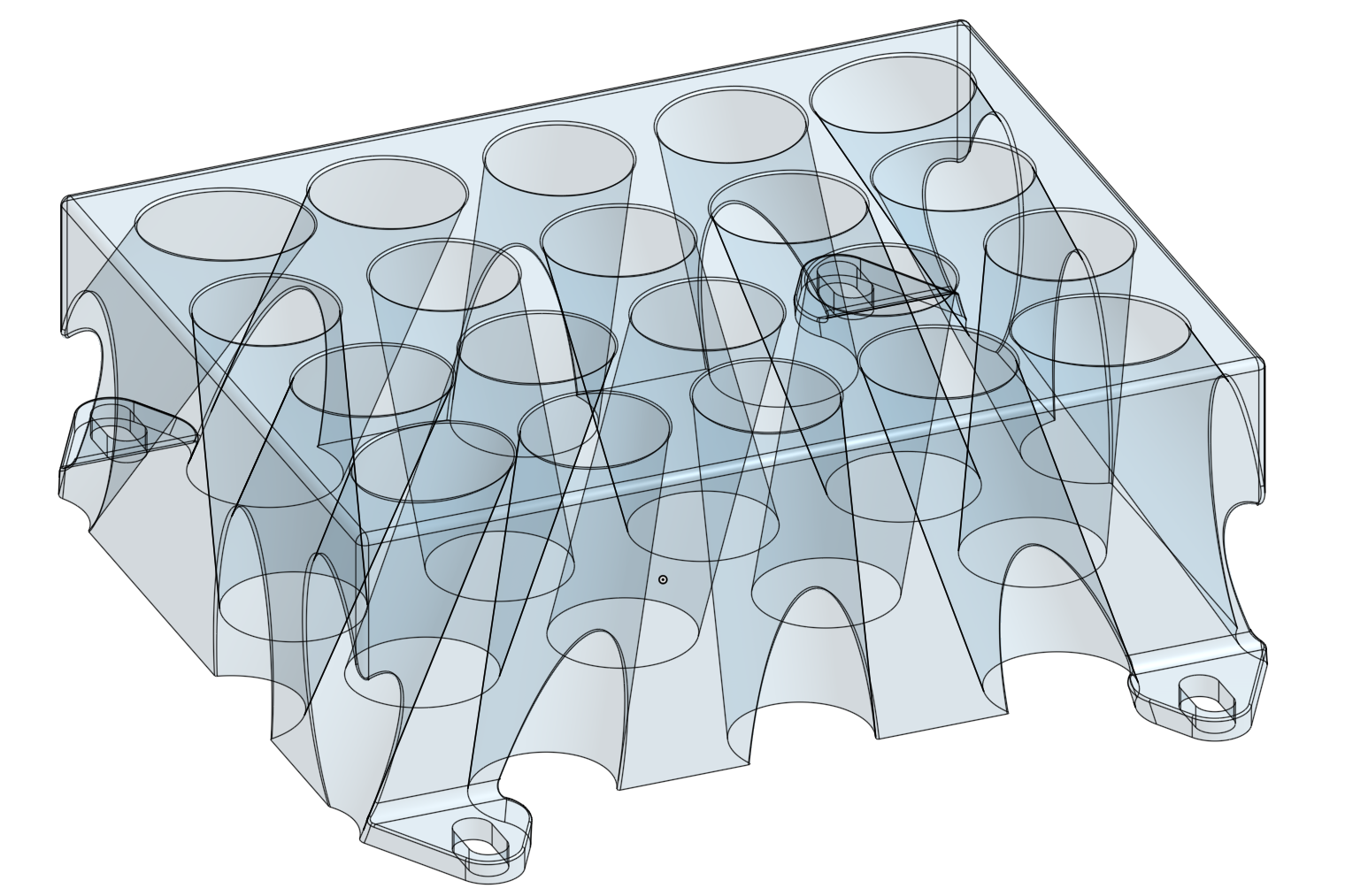}
             \label{fig:hole_block}
         \end{subfigure}
        \caption{(Left) Robot with peg setup. (Right) Training block with different angled holes.}
        \label{fig:robot_imgs}
    \end{figure}    
    \subsubsection{Setup} 
    For the physical robot experiments, a Franka Emika Panda arm is equipped with a 3D-printed peg and a 3D-printed board containing 20 holes at varying orientations, as shown in \autoref{fig:robot_imgs}.\footnote{Videos of our real-robot experiment can be found on our anonymous website: \hyperlink{https://sites.google.com/view/roborel/home}{https://sites.google.com/view/roborel/home}} Specifically, 
    the range of hole orientations lies
    in \(\mathbf{\Delta} = [-\delta_x, -\delta_y] \times [\delta_x, \delta_y]\) where \(\delta_x=30^\circ\) and \(\delta_y=15^\circ\).
    We initially collect 50 demonstration trajectories per hole to rapidly bootstrap training of single-task agents, which subsequently gather 1,000 trajectories per hole using RLPD \citep{ball2023efficient}. These trajectories utilize a dense reward defined as the negative Euclidean distance between the peg tip and the target position.
    Robot control is handled through an action set of deltas in the position and orientation of the end-effector and an impedance controller which tracks these deltas using SERL \citep{luo2024serl}. The observations received by the agent are the relative pose 
    of the robot end-effector w.r.t.~the starting position, its velocity, and the goal location w.r.t~the starting position. 
    
    We select a policy checkpoint for each single-task agent to balance exploration and performance (see Sec.~\ref{par:method_policy_replay}).
    We use these checkpoints to construct the offline dataset, and train a VAE to learn a latent belief representation (see Sec.~\ref{subsec:belief_pretrain}).
    We select meta-agent checkpoints for evaluation as described in Sec.~\ref{subsec:method_meta_policy_eval} and evaluate them on (1) The original 20 training holes, and (2) A board rotated by \(30^\circ\) in the z-axis 
    producing 20 new holes, none matching the orientations from the training set.

    \subsubsection{Results} 
\begin{figure}
        \centering
        \begin{subfigure}[htb]{0.49\textwidth}
            \includegraphics[width=\linewidth]{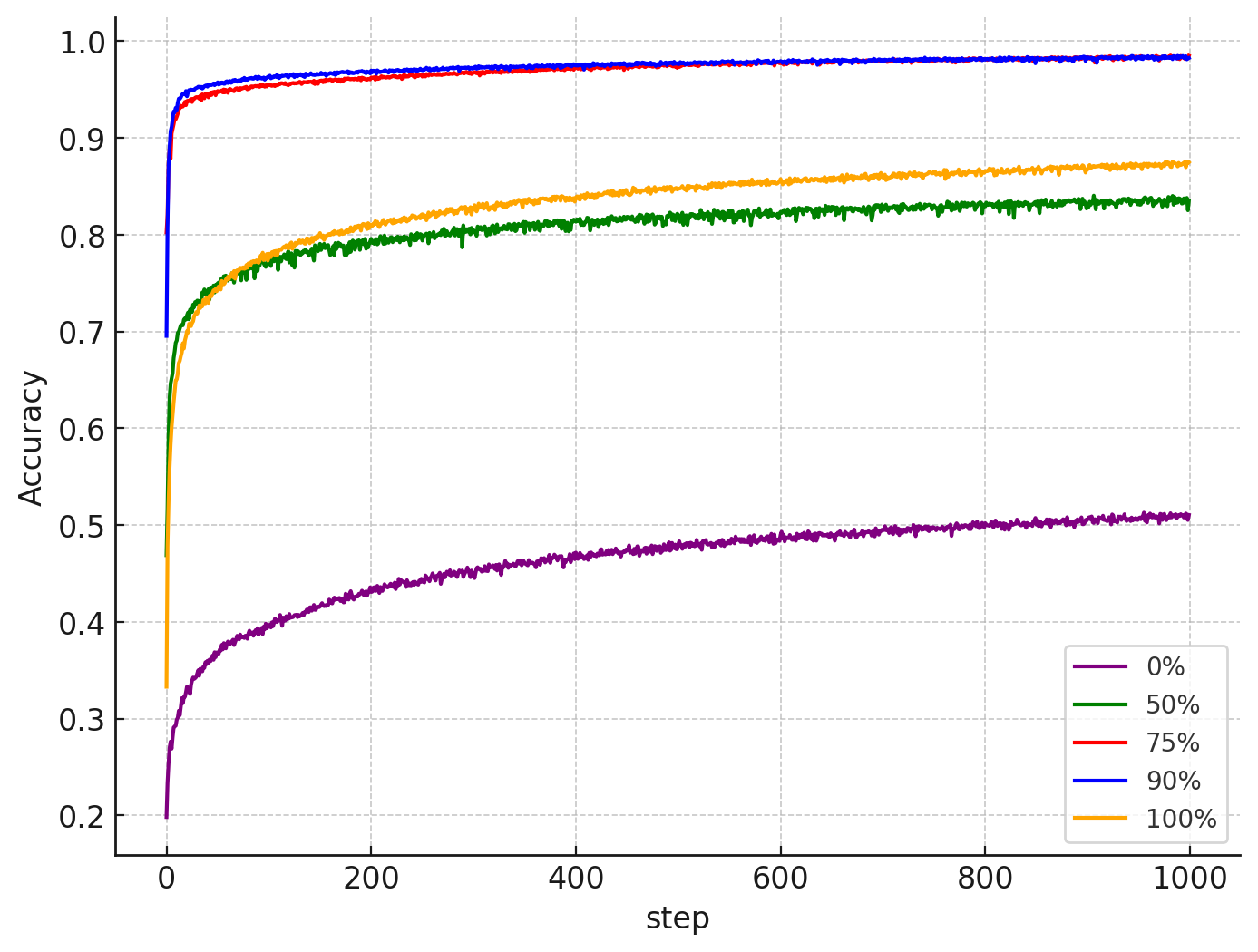}
        \end{subfigure}
        \begin{subfigure}[htb]{0.49\textwidth}
            \includegraphics[width=\linewidth]{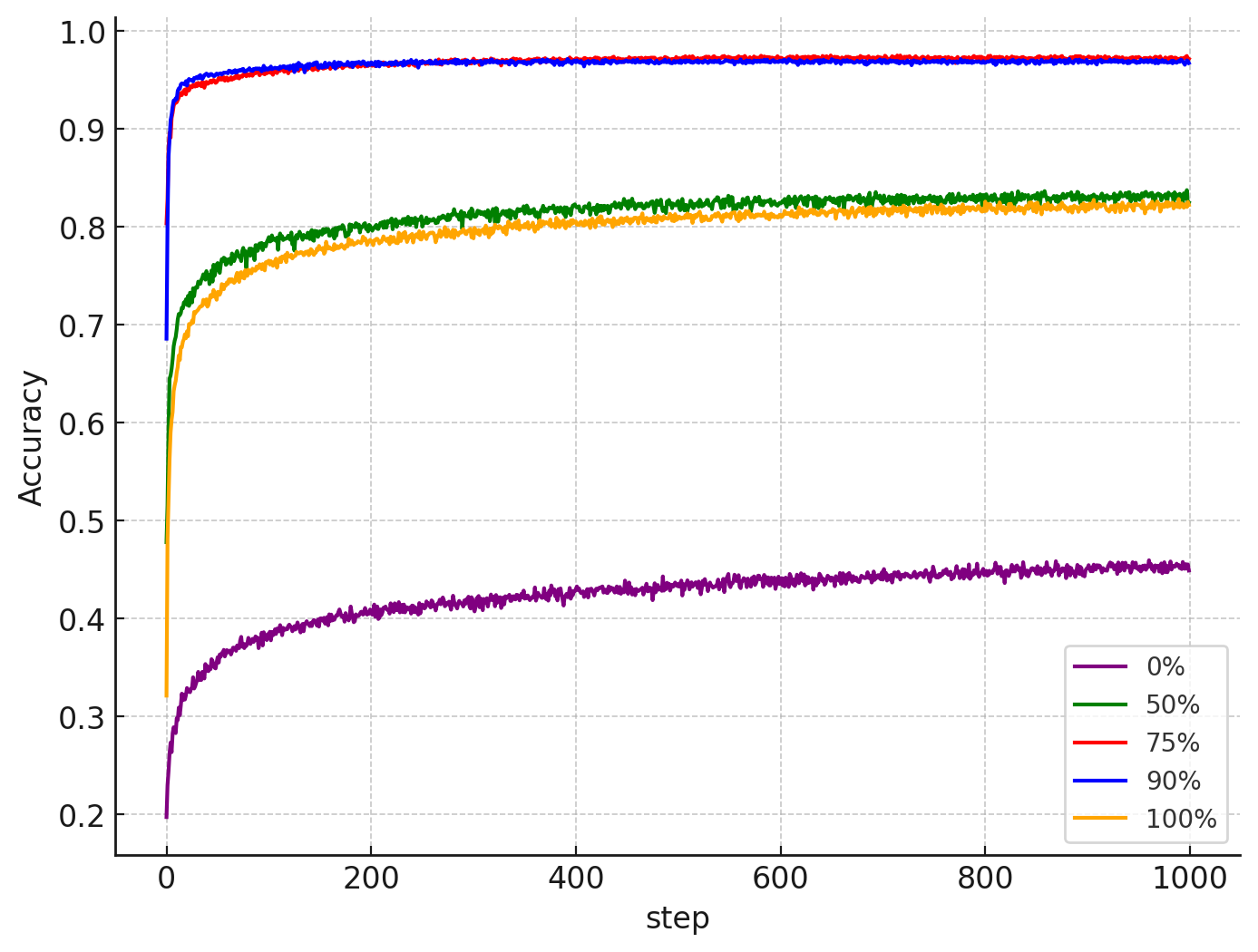}
        \end{subfigure}
        \caption{train (left) and validation (right) accuracy scores of classifiers on belief datasets created by encoders with various hyperparameters for the real robot experiments. We found that dropout percentage on transition data in the decoder during training was a crucial hyperparameter, and the VAE trained with 75\% dropout yielded the best accuracy score in both training and validation sets (with the 90\% dropout rate being a very close second}
        \label{fig:tsne_comparisson}
    \end{figure}

    As described in \autoref{appendix:vae}, we train VAEs with decoders conditioned on the full transition data, a dropout of [ 50\%, 75\%, 90\%] on decoder input of transition data, and no conditioning on transitions at all, meaning we use only the latent sample to decode the next state. Because in BOReL the VAE decoder is conditioned on the ground-truth previous state and action when predicting future observations, this can lead to the belief becoming uninformative: the decoder relies heavily on the past state and action, making the prediction task too easy and causing it to ignore the belief input entirely when the dataset is small. To mitigate this issue and encourage the model to encode task-specific information in the belief, we apply a dropout rate to the state and action inputs of the decoder. Through empirical ablation (see \autoref{fig:tsne_comparisson}), we find 
    that applying strong (but not total) dropout effectively balances decoder reliance on the belief.
    We evaluate them quantitatively as described in \ref{subsec:belief_eval} and seen in Figure \ref{fig:tsne_comparisson}. 

    We select the VAE with the best accuracy on the datasset (dropout rate of 75\%) and use it for meta agent training. We evaluate the checkpoint selected according to Sec.~\ref{subsec:method_meta_policy_eval} on all 20 training tasks and 10 randomly selected tasks from the new rotated block, for 3 episodes consisting of 2 sub-episodes and average the results across all runs (see \autoref{tab:results_robot_data}). We compare our method to standard offline implementation of CQL~\citep{kumar2020conservative}, trained on the entire offline dataset, to highlight the impact and importance of both policy replay and belief utilization. As seen in \autoref{tab:results_robot_data}, \methodname{} 
    significantly improves performance across all tasks.
    In our task setup, each step the peg tip is above the goal depth incurs a reward of -1 and takes 0.1 seconds. We therefore report the average improvement on time to reach the goal (in seconds) calculated by the average reward improvement between 2 sub-episodes. This demonstrates how well the policy has adapted to the task: it requires much less time and fewer actions to solve it in the second attempt. 
    
    \begin{table}[htbp]
    \centering
    \caption{Performance of the final selected checkpoint averaged over tasks. We report the success rate for the best of 3 runs to demonstrate that our method can fully adapt to different tasks within two trials. Additionally, we report the average time improvement (compared to the first attempt) as a measure of adaptation speed.}
    \label{tab:results_robot_data}
    \medskip
    \begin{small}
    \begin{adjustbox}{width=\textwidth,center=\textwidth}
    \begin{tabular}{l | l | c | c | c | c | c}
    Method & Eval Split & \makecell{Avg. Success\\ Rate (\%) $\uparrow$} & \makecell{Max Success\\ Rate (\%) $\uparrow$} & \makecell{First Sub-\\Episode (\%) $\uparrow$} & \makecell{Second Sub-\\Episode (\%) $\uparrow$} & \makecell{Avg. Time\\ Improvement (sec)\\ (First Sub-Episode) $\uparrow$} \\
    \hline
    \multirow{2}{*}{CQL~\citep{kumar2020conservative}} 
    & Train & 0 & 0 & - & - & - \\
    & Test  & 13.33 & 20 & - & - & - \\
    \hline
    \multirow{2}{*}{\methodname{}~(Ours)} 
    & Train & \textbf{76.67} & \textbf{100} & 53.33 & \textbf{71.67} & \textbf{2.072 (6.59)} \\
    & Test  & 70 & 90 & \textbf{60} & 66.67 & 0.817 (5.49) \\
    \end{tabular}
    \end{adjustbox}
    \end{small}
    \end{table}
    We observe that while the maximum success rate over the 3 runs is 100\%, the average rate is around 75\%. We believe these fluctuations are due to the VAE not separating the tasks well enough on real world data. This may be the result of insufficient training data, or the fact that real world data is noisy and therefore task identification requires more informative samples. We present further evidence to support these hypotheses in \autoref{appendix:belief_eval}. On test tasks, we note that the lower average success rate is in part due to similarities to training tasks: the policy wrongfully classifies them and acts according to the training tasks in the offline dataset. 
    We further analyze this behavior in \autoref{appendix:belief_eval}.
    
%===============================================================================

\section{Conclusion}
\label{sec:conclusion}
    We presented \methodname, a recipe for applying offline meta-RL to real robots. We designed a set of tools and procedures for informative and meaningful data collection, belief analysis, and practical policy evaluation. These contributions address key issues in scaling offline meta-RL to robotic platforms: the challenge of collecting diverse, informative offline data and the impracticality of online policy selection during deployment. By evaluating on a challenging peg insertion task, we demonstrate that our approach enables rapid task adaptation (within just two trials) using only pose-based state information. Our experiments show that policy replay is crucial for mitigating MDP ambiguity, and that belief quality can be reliably assessed offline without the need for meta agent training and evaluation.
    
\section*{Acknowledgments}
This research was funded by the European Union (ERC, Bayes-RL, 101041250). 
Views and opinions expressed are however those of the author(s) only and do not necessarily reflect those of the European Union or the European Research Council Executive Agency (ERCEA). Neither the European Union nor the granting authority can be held responsible for them.
%===============================================================================

\bibliography{references} 

\newpage
\appendix 

\section*{Appendix}
\section{Extended Policy Replay Study}
\label{appendix:policy_replay_ablation}
\begin{figure}[htb]
        \centering
        \begin{subfigure}[htb]{0.49\textwidth}
            \includegraphics[width=\linewidth]{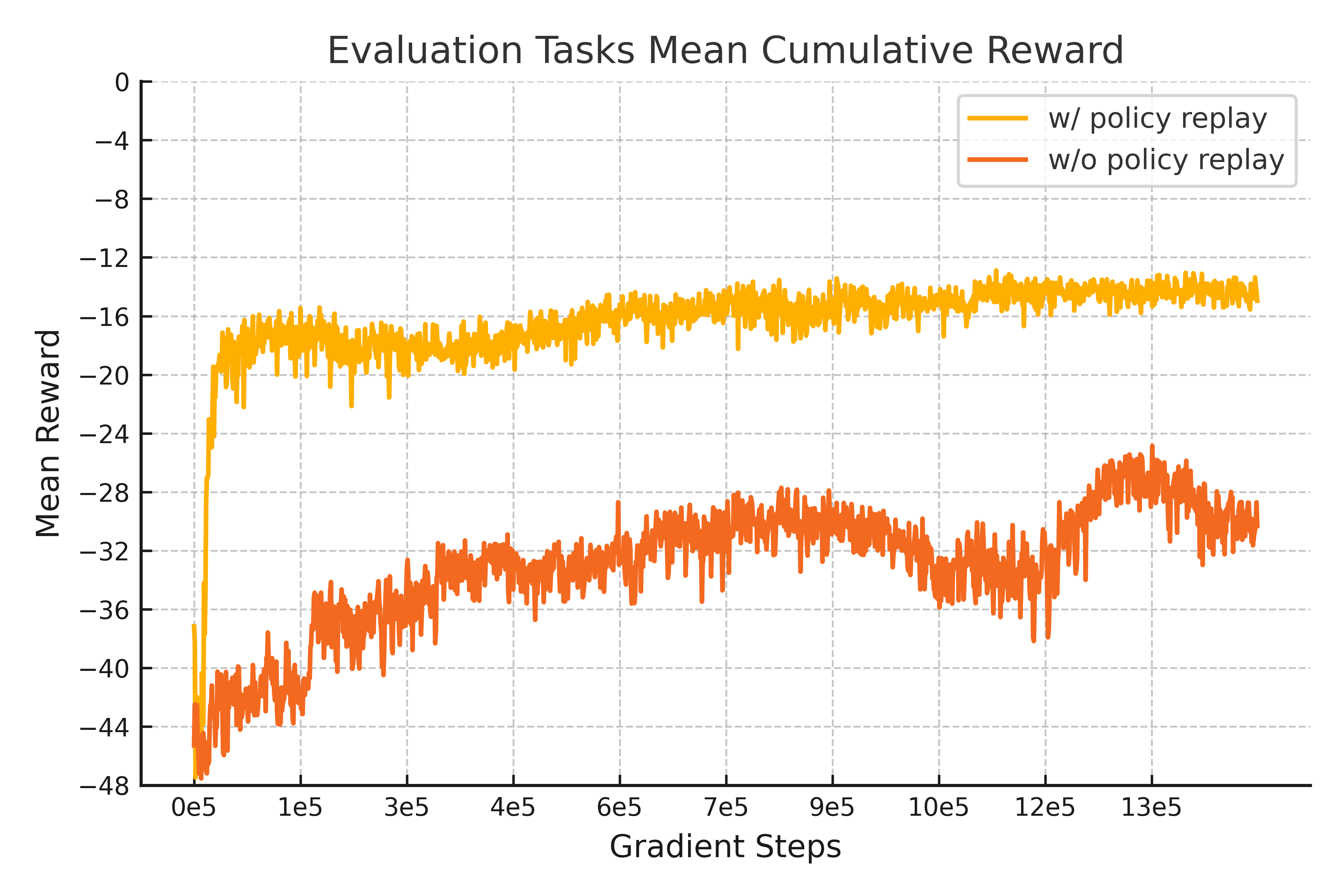}
        \end{subfigure}
        \begin{subfigure}[htb]{0.49\textwidth}
            \includegraphics[width=\linewidth]{figures/eval_success_rate_plot_highres.png}
        \end{subfigure}
        \caption{Comparison of meta policy evaluation over 150 unseen tasks in both average cumulative reward (left) and average success rate (right). metrics where taken over 5 rollouts of each policy over each task.}
        \label{fig:policy_replay_ablation_full}
    \end{figure}

    To evaluate the necessity of policy replay for task identification leading to rapid and robust adaptation to new tasks, we train a VAE and meta-policy in simulation both with and without the policy replay data. The former, i.e. the VAE and meta-policy trained with the policy replay data, are the ones we use to produce our final results documented in Appendix~\ref{appendix:sim_exps}. We compare this model with one trained without policy replay, using only the original single RL agents training data. We compare success rate and average total reward metrics in Figure~\ref{fig:policy_replay_ablation_full}.
    
\begin{figure}[htb]
        \centering
        \begin{subfigure}[htb]{0.49\textwidth}
            \includegraphics[width=\linewidth]{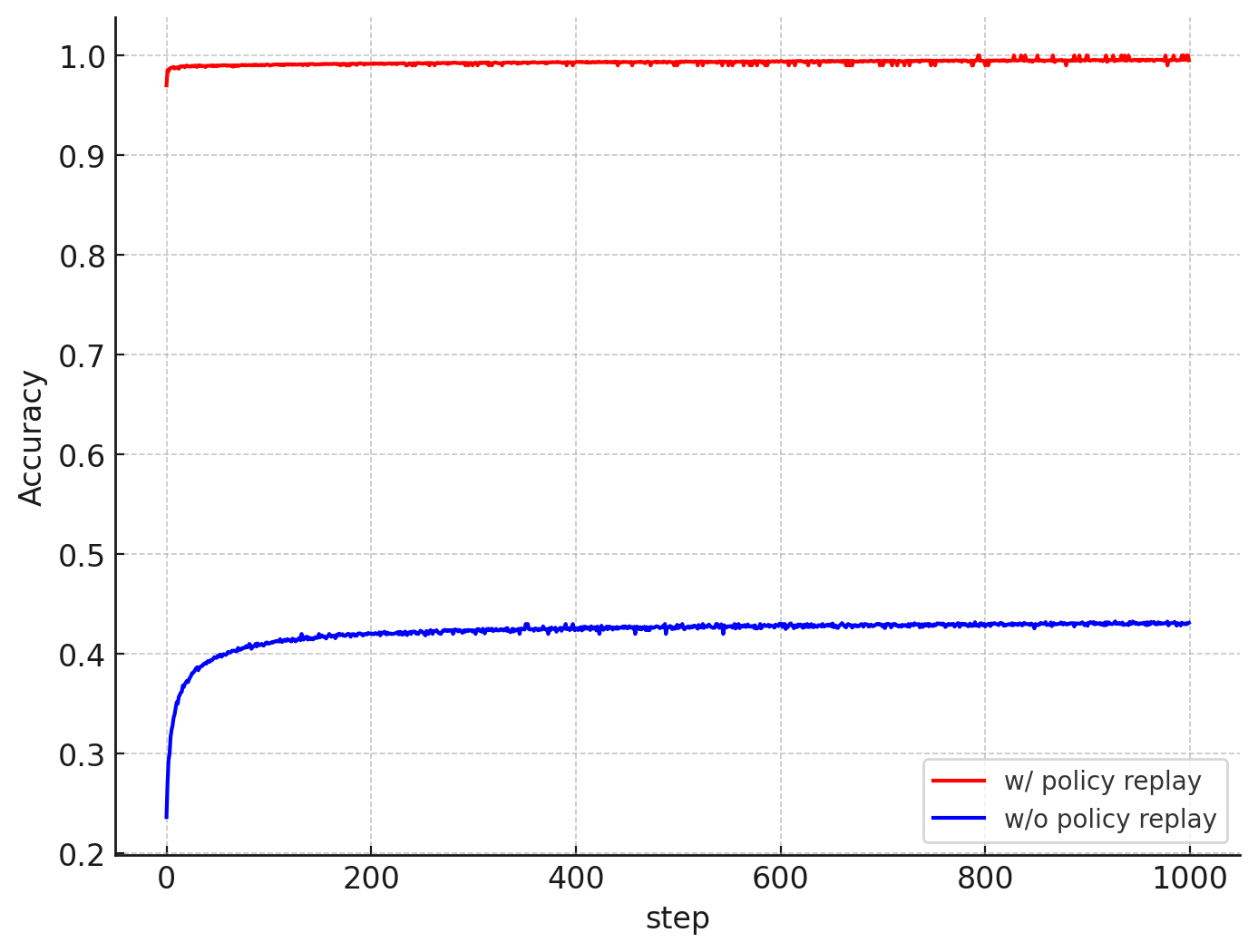}
        \end{subfigure}
        \begin{subfigure}[htb]{0.49\textwidth}
            \includegraphics[width=\linewidth]{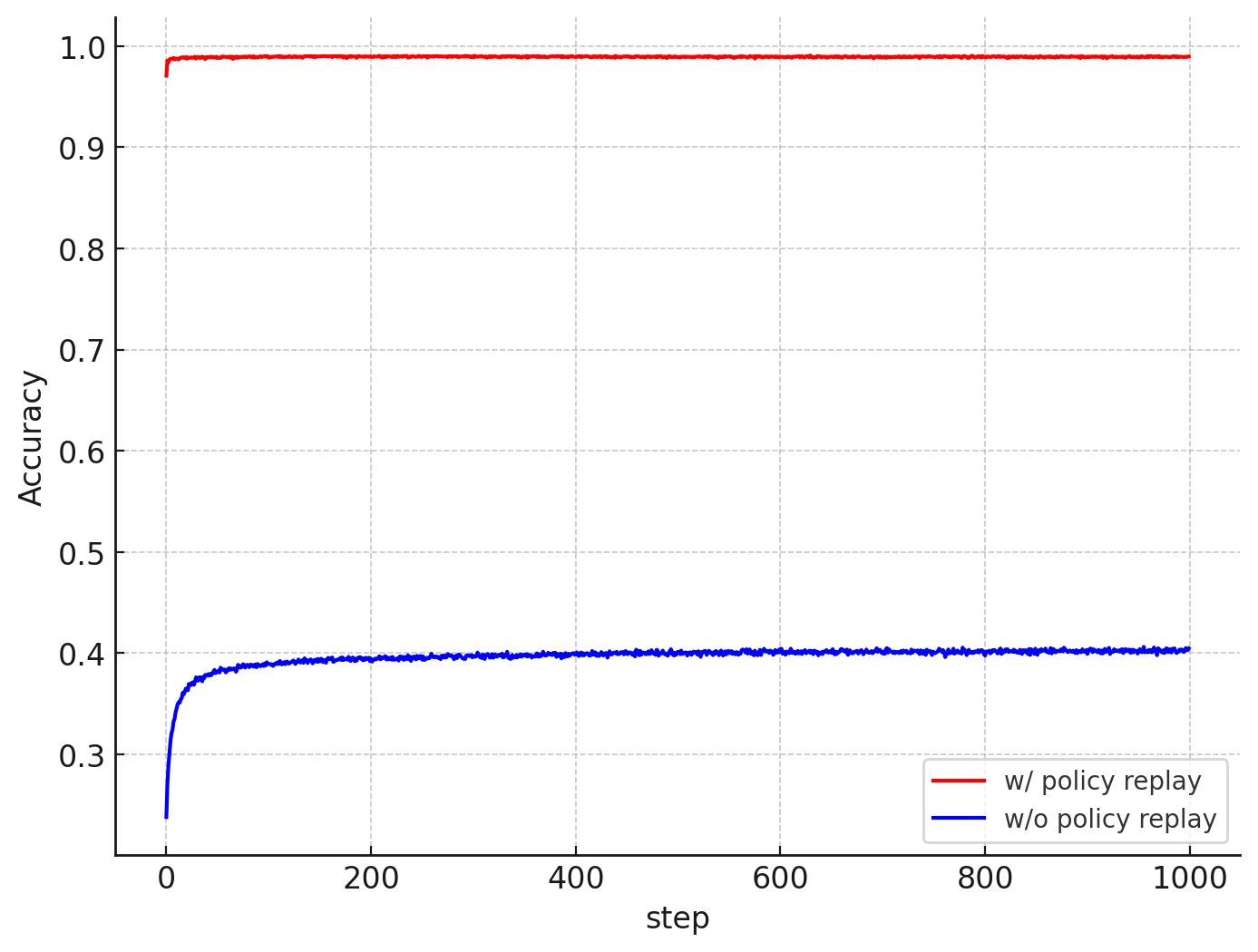}
        \end{subfigure}
        \caption{train (left) and validation (right) accuracy scores of classifiers on belief datasets created by encoders with (red) and without (blue) policy replay in the dataset.}
        \label{fig:policy_replay_ablation_tsne}
    \end{figure}

    To investigate further, we quantitatively compare the belief of both VAEs, using a NN classifier with a single hidden layer with 256 units, over the beliefs space learned by the VAE, similar to the process described in Appendix~\ref{appendix:belief_eval}. Results can be seen in Figure~\ref{fig:policy_replay_ablation_tsne}.
    
    We find that removing the policy replay sub-episode from the data removes the ability of the VAE to differentiate between tasks, leading to the poor downstream behavior demonstrated by the meta-policy. This is in spite of additional failure data presented in the originally collected single RL agent training data, leading to the conclusion that policy replay data is required in order to learn to adapt to new tasks.

\section{Data Collection Total Success Rate Ablation}
\label{appendix:total_success_rate}
\begin{figure}[!htb]
        \centering
        \includegraphics[width=\linewidth]{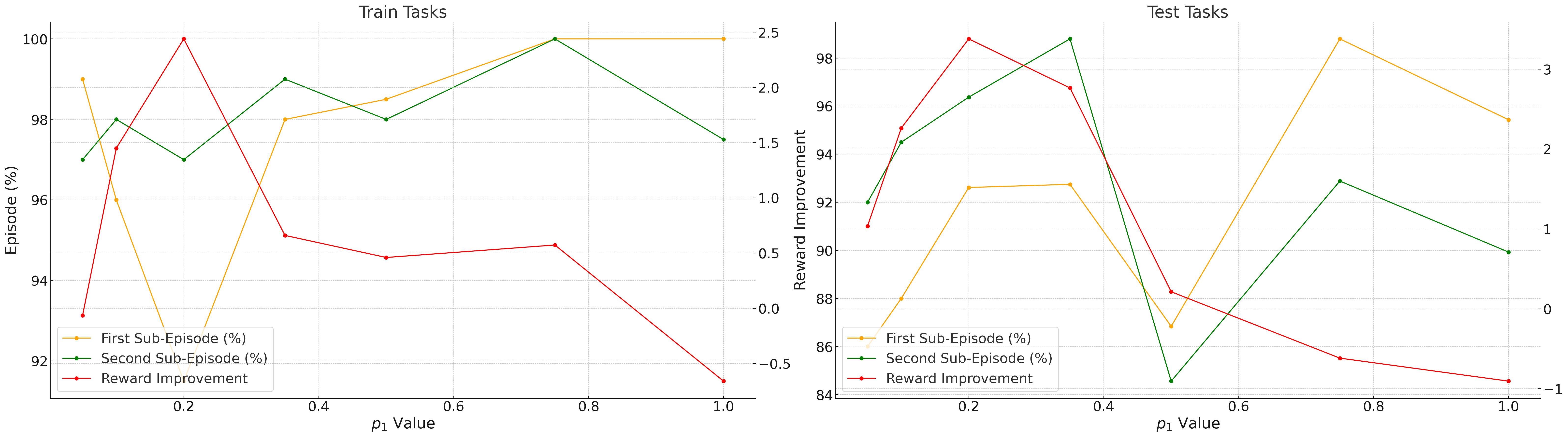}
        \caption{Performance metric comparison of meta agents with different $p_1$ value datasets.}
        \label{fig:p1_ablation}
    \end{figure}

    We examine the affect of the value set for the total success rate (i.e. $p_1$ in {Alg.}~\ref{algo:init_data_collection}) in the collected dataset. For this purpose we create different datasets in simulation, each with a different percentage of successful rollouts. Each task has the same amount of total success percentage in the dataset and all tasks have an equal amount of trajectories. The policy replay data for all datasets is identical. We train a VAE and meta-policy according the Alg.~\ref{alg:roborel} on each of these datasets and compare the success rate and average total reward accumulated after selecting the best evaluation point. We experimented with a range of values for $p_1$;  results are in Table~\ref{tab:total_success_rate_ablation} and Figure~\ref{fig:p1_ablation}.
    \begin{table}[htbp]
    \centering
    \caption{Performance of meta-agent with different $p_1$ value datasets. Along with success rate in the first and second sub-episodes, we compare the reward improvement rate between episodes. Better improvement correlates with better adaptation to new tasks.}
    \label{tab:total_success_rate_ablation}
    \medskip
    \begin{small}
    \begin{adjustbox}{width=\textwidth,center=\textwidth}
    \begin{tabular}{r | l | c | c | c | c }
    $p_1$ Value & Eval Split & \makecell{Avg. Success\\ Rate (\%) $\uparrow$} & \makecell{First Sub-\\Episode (\%) $\uparrow$} & \makecell{Second Sub-\\Episode (\%) $\uparrow$} & \makecell{Avg. Reward\\ Improvement \\ (First Sub-Episode) $\uparrow$} \\
    \hline
    \multirow{2}{*}{0.05 (5\%)} 
    & Train & 99 & 99 & 97 & -0.065 (-5.33) \\
    & Test  & 92 & 86 & 92 & 1.037 (-8.94) \\
    \hline
    \multirow{2}{*}{0.1 (10\%)} 
    & Train & 100 & 96 & 100 & 1.45 (-6.295) \\
    & Test  & 94.5 & 88 & 94.5 & 2.263 (-8.918) \\
    \hline
    \multirow{2}{*}{0.2 (20\%)} 
    & Train & 97 & 91.5 & 97 & 2.44 (-7.515) \\
    & Test  & 96.376 & 92.617 & 96.376 & \textbf{3.38 (-9.149)} \\
    \hline
    \multirow{2}{*}{0.35 (35\%)} 
    & Train & 100 & 100 & 99 & 0.66 (-5.0) \\
    & Test  & \textbf{98.8} & 92.75 & \textbf{98.8} & 2.766 (-7.52) \\
    \hline
    \multirow{2}{*}{0.5 (50\%)} 
    & Train & 98.5 & 98.5 & 98 & 0.46 (-4.885) \\
    & Test  & 86.84 & 86.84 & 84.56 & 0.214 (-8.412) \\
    \hline
    \multirow{2}{*}{0.75 (75\%)} 
    & Train & 100 & 100 & 100 & 0.575 (-4.49) \\
    & Test  & \textbf{98.8} & 98.8 & 92.886 & -0.617 (-5.7) \\
    \hline
    \multirow{2}{*}{1.0 (100\%)} 
    & Train & 100 & 100 & 97.5 & -0.66 (-4.195) \\
    & Test  & 95.436 & 95.436 & 89.93 & -0.905 (-5.766) \\
    \end{tabular}
    \end{adjustbox}
    \end{small}
    \end{table}
    
    We note that the success rates of the-meta policy in both train and test tasks is comparable between $p_1$ values of 0.75 and above and values in the optimal range of 0.2-0.35. However, setting $p_1$ to these higher values, performance falls short when comparing the reward improvement metric. This indicates that the meta-policy is very good at exploring the task space, but is not learning from the experience it gathers. The lower rate of unsuccessful rollouts lowers the ability of the trained meta-policy to optimize the actions in a task and re-introduces the problem of MDP ambiguity \citep{dorfman2021offline}.
    
    In light of these results, we opt to use the value showing the best overall performance in this test, namely $p_1 = 0.35$, for our data collection procedure in the real robot setting. We note as well that this implies that the first sub-episode data is used to discern the current task and the second sub-episode data is used for policy optimization once a steady belief has been reached and the task has been identified.

\section{VAE Architecture, Training Procedure and Variations}
\label{appendix:vae}

    The VAE model consists of two main components: a \textbf{belief encoder} and a \textbf{state decoder}.

    \textbf{Belief Encoder}. The encoder processes transitions consisting of state, action, reward, and next state. Each input element is passed through an embedding layer followed by a ReLU-activated projection layer. During training, we use batches of full-length trajectories. After the projection layer, the transitions are passed to a GRU, enabling the model to incorporate temporal context. The GRU's hidden state is then passed to a final output layer, which varies depending on the latent distribution used (e.g., Gaussian or categorical).

    \textbf{Decoder}. The decoder is conditioned on the latent variable produced by the encoder for each timestep, along with the corresponding state and action. Its goal is to reconstruct the full trajectory—both past and future states. Inputs to the decoder are also embedded and projected using ReLU-activated layers, but instead of a GRU, the decoder uses a two-layer MLP.

     \textbf{Latent Distributions}. In addition to the standard Gaussian latent distribution used by \citet{dorfman2021offline}, we experimented with a categorical latent distribution~\citep{hafner2020mastering} to assess its influence on the learned beliefs.

    \begin{itemize}
        \item The \textbf{categorical latent} uses 8 categories with 4 classes each, resulting in a 32-dimensional belief vector. The final layer of the encoder is a single linear layer with ReLU activation, which outputs the logits for the categorical distribution.
        \item The \textbf{Gaussian latent} has an n-dimensional latent space, where the belief is represented as the concatenation of the mean and standard deviation vectors, resulting in a 2n-dimensional output. The encoder uses two separate linear layers (one for the mean, one for the standard deviation), both with ReLU activations.
    \end{itemize}
    
    While categorical latents offer a potentially more structured or discrete belief space, we observed minimal impact on downstream meta-policy performance (see Table~\ref{tab:sim_results}).

    \textbf{Training}. The loss and training procedure follow the methodology of \citet{dorfman2021offline}. When using dropout on transition inputs to the decoder, we apply it after the embedding layer and before the projection layer. This stochastic removal of parts of the input (e.g., random states or actions) forces the decoder to rely more heavily on the latent belief for accurate trajectory reconstruction, thereby encouraging the encoder to learn more informative task representations. We provide the full set of hyper-parameters used to train the VAE in Table~\ref{tab:vae_sim_train_params} and Table~\ref{tab:vae_robot_train_params} in Appendix~\ref{appendix:hyperparams}.

\section{Belief Quality Evaluation}
\label{appendix:belief_eval}
    To evaluate the quality of the VAE encoder as a belief estimator we generate a belief dataset comprised of the encoded belief for every transition in our full dataset (including policy replay data). 
    Using this dataset we train a NN classifier with a single hidden layer of 256 units. The input to this classifier is the full belief dimension (i.e. 2n for the guassian latent and 32 for the categorical latent) and the output are logits with dimension equal to the number of training tasks in the dataset. We use the cross entropy loss to update the classifier weights and log the accuracy of it's predictions on both the train and validation subsets of the full dataset (as in common classification problems). We score the different VAEs based on their accuracy scores at the moment overfitting is observed, indicated by the increase in loss on the validation subset.
    Using an offline classifier allows us to select the best possible belief encoder for meta training, reducing the amount of meta training procedures and meta agent evaluations, while also signaling any possible non-optimal belief estimation by a certain VAE architectures indicating a problem with this component before moving onward in the training process. 

\begin{figure}[!htb]
        \centering
        \begin{subfigure}[htb]{0.49\textwidth}
            \includegraphics[width=\linewidth]{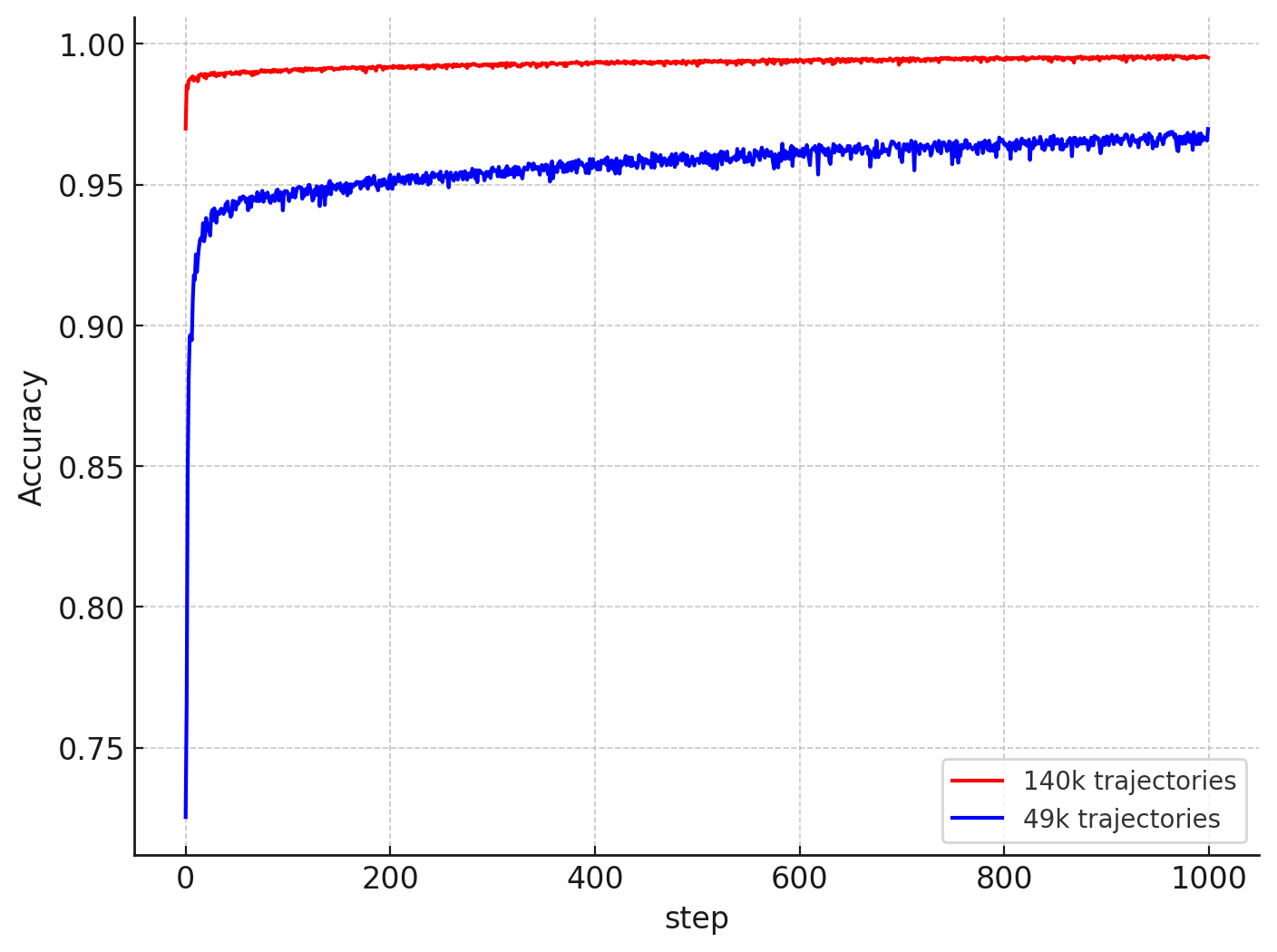}
        \end{subfigure}
        \begin{subfigure}[htb]{0.49\textwidth}
            \includegraphics[width=\linewidth]{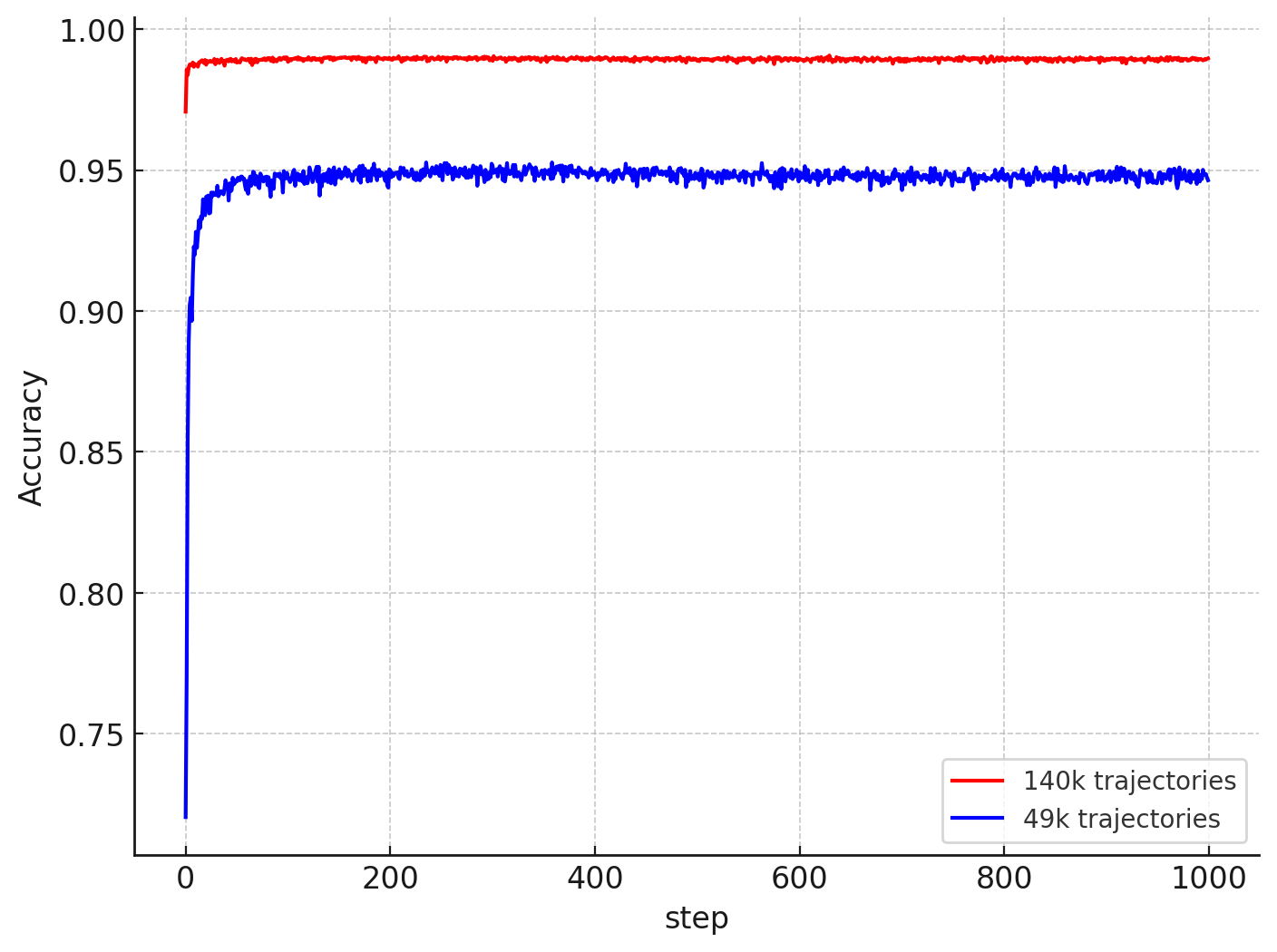}
        \end{subfigure}
        \caption{train (left) and validation (right) accuracy scores of classifiers on belief datasets created by VAEs trained on 140,000 trajectories (red) and 49,000 trajectories (blue). Smaller datasets create lower accuracy scores implying poor belief estimation which impedes meta-policy optimization downstream.}
        \label{fig:tsne_dataset_size}
    \end{figure}

    We train the same classifier architecture for two simulated datasets with the same characteristics of total success rate (35\%), use of policy replay and equal number of rollouts per task. The datasets differ in size (140,000 trajectories vs. 49,000 trajectories). Results for the classifier's accuracy on both train and validation subsets can be seen in Figure~\ref{fig:tsne_dataset_size}.
    We note that the larger dataset improves belief representations, making transitions from the same task more consistent in hyper-state space. This increases the effective task-specific data available to the meta-policy, enhancing its ability to optimize behavior. In contrast, poor accuracy causes the meta-policy to treat transitions from the same task as if they belong to different ones, reducing training efficiency.

\section{RoBOReL Algorithm}
\label{appendix:roborel_algo}

    Algorithm~\ref{alg:roborel} outlines our full method. A set of training tasks are selected out of a distribution. Data is collected over them in a structured manner and used for learning an embedding describing a task in this distribution which facilitates meta policy optimization on any task in the distribution.
    
    \begin{algorithm}[!htb]
    \caption{\methodname}
    \begin{algorithmic}[1]
    \label{alg:roborel}
    \STATE \textbf{Input:} Set of training tasks \(\{\mathcal{M}_i\}_{i=1}^{N}\), replay buffers \(\{B_i\}_{i=1}^{N}\),  policy replay buffers \(\{B^{pr}_i\}_{i=1}^{N}\)
    \STATE Run Initial Data Collection (using \autoref{algo:init_data_collection})
    \STATE Run Policy Replay (using \autoref{algo:policy_replay})
    \FOR{\(i=1\) to \(N\)}
        \STATE (Randomly shuffle \(B^{pr}_i\) and concatenate to trajectories in \(B_i\)) = \(\mathcal{D}_i\) \(\rightarrow\) \(\mathcal{D}\)
    \ENDFOR
    \STATE Train VAE on \(\mathcal{D}\)
    \STATE Augment states in \(\mathcal{D}\) with VAE encoder to create \(\mathcal{D}^{aug}\)
    \STATE Train CQL on \(\mathcal{D}^{aug}\)
    \STATE Select checkpoint using $\alpha'$ (see Sec.~\ref{subsec:method_meta_policy_eval}) and evaluate it
    \end{algorithmic}
    \end{algorithm}
    
    Algorithm~\ref{algo:init_data_collection} follows the procedure described in Section~\ref{par:method_init_data_collection} where a single RL agent is trained for each task in the training set and an exploratory mid-way policy is stored for later use.
    
    \begin{algorithm}[H]
    \caption{Initial Data Collection}
    \begin{algorithmic}[1]
    \label{algo:init_data_collection}
    \STATE \textbf{Input:} Set of training tasks \(\{\mathcal{M}_i\}_{i=1}^{N}\), replay buffers \(\{B_i\}_{i=1}^{N}\),  policy replay buffers \(\{B^{pr}_i\}_{i=1}^{N}\)
    \STATE \textbf{Hyperparameters:} total success rate threshold \(p_1\), policy replay threshold \(p_2\) number of trajectories per task \(T\)
    \FOR{task in \(\{\mathcal{M}_i\}_{i=1}^{N}\)}
        \WHILE{success rate in \(B_i < p_1\) \textbf{and} length(\(B_i\)) \(< T\)}
            \STATE train policy \(\pi_i\) on task \(\mathcal{M}_i\)
            \IF{success rate(\(\pi_i\)) \(\geq p_2 \)}
                \STATE save checkpoint of \(\pi_i\) (\(\pi_{i,p_2}\))
            \ENDIF
        \ENDWHILE
    \ENDFOR
    \end{algorithmic}
    \end{algorithm}

    Algorithm~\ref{algo:policy_replay} follows the procedure detailed in Section~\ref{par:method_policy_replay} where a partially trained single-task policy $\pi_{j,p_2}$ trained on task $j$ is rolled out on all tasks $\mathcal{M}_i$ in the training set. This is done using every policy $\pi_{j,p_2}$ from all tasks $j\in N$. As discussed in Sec.~\ref{subsec:method_data_collection}, we select $40\%\leq p_2 \leq 50 \%$, as these values strike a balance between exploration and task performance. 
    
    \begin{algorithm}[H]
    \caption{Policy Replay}
    \begin{algorithmic}[1]
    \label{algo:policy_replay}
    \STATE \textbf{Input:} Set of training tasks \(\{\mathcal{M}_i\}_{i=1}^{N}\), replay buffers \(\{B_i\}_{i=1}^{N}\),  policy replay buffers \(\{B^{pr}_i\}_{i=1}^{N}\), checkpointed policies \(\{\pi_{j,p_2}\}_{j=1}^{N}\)
    \FOR{\(i=1\) to \(N\)}
        \FOR{\(j=1\) to \(N\)}
            \STATE Rollout \(\pi_{j,p_2}\) on task \(\mathcal{M}_i\) and save to \(B^{pr}_i\) length(\(B_i\))\(/N\) times.
        \ENDFOR
    \ENDFOR
    \end{algorithmic}
    \end{algorithm}

\section{Simulation Experiments}
\label{appendix:sim_exps}

    As described in Sec.~\ref{subsec:sim}, we conduct simulation experiments to validate our design choices for \methodname {}~and to empirically select some of its parameters. In this section, we describe our simulation environment and experimental setup.
    
     \begin{wrapfigure}{R}{0.3\textwidth}
         \begin{subfigure}[]{0.145\textwidth}
             \centering
             \includegraphics[width=\textwidth]{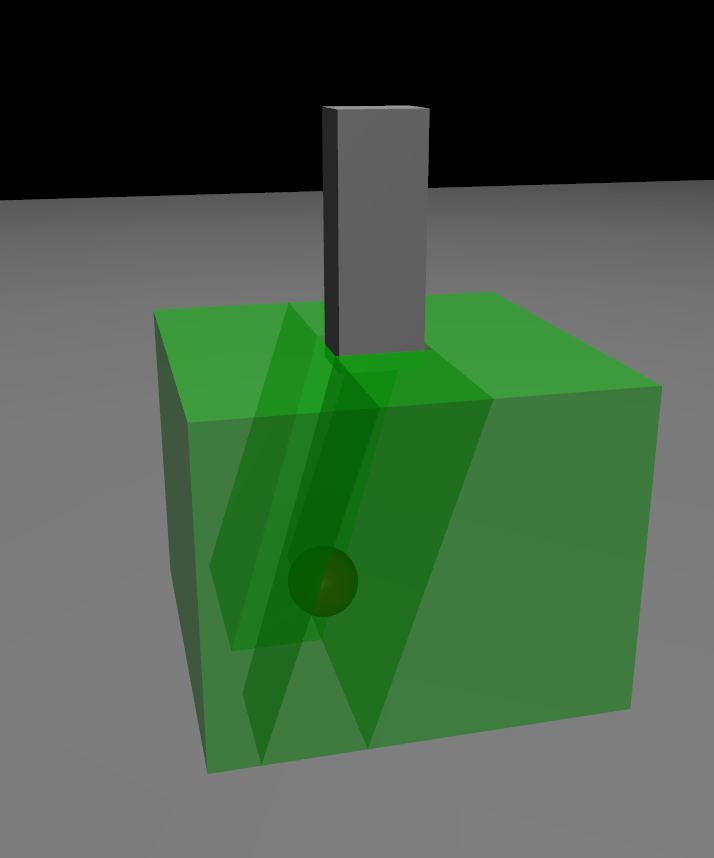}
             \label{fig:sim_reset}
         \end{subfigure}
         \begin{subfigure}[]{0.145\textwidth}
             \centering
             \includegraphics[width=\textwidth]{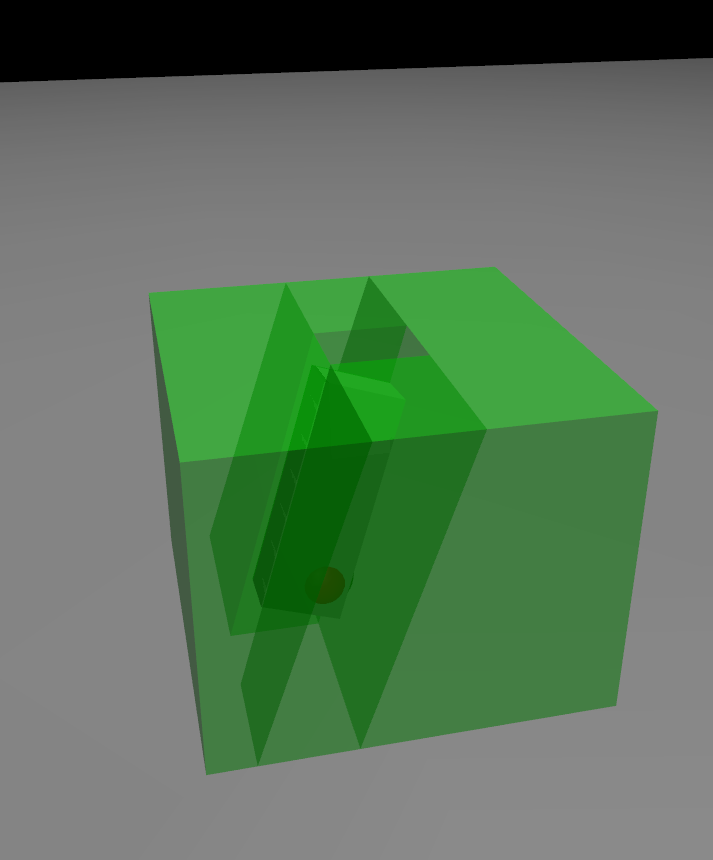}
             \label{fig:sim_end}
         \end{subfigure}
        \caption{Initial position (left) and final position (right) visualized in the simulator for a specific set of angle rotations around the X and Y axis respectively, i.e. a specific task.}
        \label{fig:sim_imgs}
    \end{wrapfigure}
    
    \paragraph{Setup} We use MuJoCo to construct a virtual peg insertion environment, in which the hole entry point remains centered, but its orientation in the XY plane varies in range \(\left[-\psi, \psi \right]^2\) where \(\psi = 20^\circ\). Data collection tasks are generated by uniformly sampling 40 distinct sets of angles within this range, denoted $\mathcal{M}_1,\dots,\mathcal{M}_{40}$.
    In all tasks, the initial position of the peg is 0.5\,cm below the hole threshold without any initial tilt. The peg is actuated at its bottom tip via 6-DoF Cartesian-space commands for position and orientation (Roll, Pitch, Yaw). 
    The observation comprises the peg pose in cartesian space and the depth of the goal position relative to the starting point. 
    
    To accommodate the sparse reward setting, common in OMRL settings, 
    the agent receives a reward of zero only if it is within 1\,cm of the goal height and \(-1\) otherwise. Initial data collection is performed using the Stable Baselines 3 \citep{raffin2021stable} implementation of Soft Actor-Critic (SAC) \citep{haarnoja2018soft} together with Hindsight Experience Replay (HER) \citep{andrychowicz2017hindsight}. During training, policies are evaluated over 5 rollouts. A policy which achieves roughly 40\% success rate on full-depth insertions is used to gather additional data with the policy replay procedure described in Algorithm~\ref{algo:policy_replay}. 
    
    We use a VAE model similar to the one in \citet{dorfman2021offline} where the approximate posterior belief distribution is Gaussian \(\left(\mathcal{N}(0, I)\right)\) and the decoder attempts to reconstruct the states of the entire trajectory based on the latent encoder output and current state and action. We additionally explore a Categorical latent distribution for modeling these trajectories, noting only minor performance differences in practice. 
    We expand on this ablation in \autoref{appendix:vae} along with additional details on the VAE architecture and training procedure. 
    
    Subsequently, we use CQL \citep{kumar2020conservative} (based on the implementation by \citet{tarasov2022corl}) to train a meta-agent.
    We augment the state returned from the environment with the latent representation of the belief from the VAE to create the hyper-state, i.e. \(s^+_t=(s_t,b_t)=(s_t,q_\phi(\mathcal{M}|\tau_{:t}))\).  
    The resulting meta-policy is evaluated during training both on the original set of 40 data collection tasks and on an additional group of 150 new tasks whose hole orientations is uniformly sampled from \(\left[-\psi, \psi \right]^2\).
    Our method is evaluated over two sub-trajectories, allowing exploration in the first and adaptation in the second; the FOCAL baseline is also evaluated through six sub-trajectories 
    (see Sec.~\ref{subsec:method_data_collection}). 

    \paragraph{Results} 
    We present simulation success rates for our method and FOCAL~\citep{li2020focal} in Table~\ref{tab:sim_results}. The values are taken over 3 different random seeds for training of the meta-agent, using the same trained VAE. As we have access to evaluation metrics along the entire training procedure, we use them to validate the checkpoint selection method described in Sec.~\ref{subsec:method_meta_policy_eval}. Here, we present the metrics evaluated at a checkpoint selected in this fashion. 
    
    \begin{table}[htbp]
    \centering
    \caption{Simulation success rate (\%) by evaluation episode, averaged across seeds. FOCAL is shown at its best and last checkpoints; choosing its best checkpoint requires simulation evaluations. Dashes indicate episodes not evaluated for \methodname{}. The low clustering quality belief variant illustrates the effect of poor task identification.}
    \label{tab:sim_results}
    \begin{small}
    \begin{adjustbox}{width=\textwidth,center=\textwidth}
    \begin{tabular}{l | l | c | c | c | c }
    Method & Eval Split & \makecell{1st Sub-\\Episode (\%) $\uparrow$} & \makecell{2nd Sub-\\Episode (\%) $\uparrow$} & \makecell{4th Sub-\\Episode (\%) $\uparrow$} & \makecell{6th Sub-\\Episode (\%) $\uparrow$} \\
    \hline
    \multirow{2}{*}{\methodname}
    & Train & 99.167$\pm1.18$ & \textbf{97$\pm0.707$} & -- & -- \\
    & Test & 82.14$\pm2.42$ & \textbf{83.89$\pm0.68$} & -- & -- \\
    \hline
    \multirow{2}{*}{FOCAL (best checkpoint)}
    & Train & 39.83$\pm1.54$ & 72$\pm5.67$ & 81.167$\pm2.32$ & 82.3$\pm2.09$ \\
    & Test & 28.04$\pm3.45$ & 57.33$\pm6.48$ & 65.06$\pm6.14$ & 67.1$\pm5.66$ \\
    \hline
    \multirow{2}{*}{FOCAL (last checkpoint)}
    & Train & 37.5$\pm1.78$ & 66.33$\pm7.53$ & 73.83$\pm8.87$ & 74.67$\pm9.42$ \\
    & Test & 29.88$\pm2.05$ & 53.55$\pm8.57$ & 60.53$\pm8.31$ & 62.65$\pm7.75$ \\
    \hline
    \multirow{2}{*}{\methodname{} w/ low clustering quality belief}
    & Train & 49.16$\pm6.88$ & 40.5$\pm8.13$ & -- & -- \\
    & Test & 38.56$\pm2.29$ & 36.55$\pm1.84$ & -- & -- \\
    \end{tabular}
    \end{adjustbox}
    \end{small}
    \end{table}
    
    On the test split, \methodname{} reaches 83.89\% success in the second episode, compared with 67.1\% for FOCAL at its best checkpoint after six episodes. Lower clustering quality sharply reduces success, consistent with the task-identification failures discussed in Appendix~\ref{appendix:belief_eval}.

\section{Hyper-parameters}
\label{appendix:hyperparams}
    We provide the hyper-parameters used in the various training procedures of \methodname{}.

    \begin{table}[h]
        \centering
        \caption{SAC + HER hyper-parameters for initial single-task data collection in simulation tasks}
        \label{tab:single_sim_train_params}
        \medskip
        \begin{tabular}{| l | c |}
        \hline
        \textbf{Parameter} & \textbf{Value} \\
        \hline\hline
        learning start step & 2000 \\
        \hline
        batch size & 512 \\
        \hline
        learning rate & 0.003 \\
        \hline
        target update weight ($\tau$) & 0.0005 \\
        \hline
        steps per episode & 24 \\
        \hline
        observation dim & 12 \\
        \hline
        HER number of sampled goals & 4 \\
        \hline
        HER online sampling & True \\
        \hline
        HER goal selection strategy & future \\
        \hline
        $p_2$ (see Sec.~\ref{subsec:method_data_collection}) & 40 \\
        \hline
        $p_1$ (see Sec.~\ref{subsec:method_data_collection}) & 35 \\
        \hline
        \end{tabular}
        \vspace*{-\baselineskip}
    \end{table}

    \begin{table}[h]
        \centering
        \caption{VAE training hyper-parameters for training over simulation tasks dataset}
        \label{tab:vae_sim_train_params}
        \medskip
        \begin{tabular}{| l | l | c |}
        \hline
        \multicolumn{2}{|c|}{\textbf{Parameter}} & \textbf{Value} \\
        \hline\hline
        \multirow{7}{*}{General}
        & state\_embed\_dim & 32 \\
        \cline{2-3}
        & action\_embed\_dim & 16 \\
        \cline{2-3}
        & n\_latent\_categories (categorical VAE) & 8 \\
        \cline{2-3}
        & n\_latent\_classes (categorical VAE) & 4 \\
        \cline{2-3}
        & latent\_dim (Gaussian VAE) & 5 \\
        \cline{2-3}
        & $\beta_{\text{KL}}$ & 0.003 \\
        \cline{2-3}
        & batch size & 64 \\
        \hline
        \multirow{7}{*}{Encoder} 
        & reward\_embed\_dim & 16 \\
        \cline{2-3}
        & use\_state & True \\
        \cline{2-3}
        & use\_action & True \\
        \cline{2-3}
        & use\_reward & True \\
        \cline{2-3}
        & use\_next\_state & True \\
        \cline{2-3}
        & hidden\_dim & 128 \\
        \cline{2-3}
        & num\_gru\_layers & 1 \\
        \hline
        \multirow{5}{*}{Decoder} 
        & use\_state & True \\
        \cline{2-3}
        & use\_action & True \\
        \cline{2-3}
        & hidden\_dim & 512 \\
        \cline{2-3}
        & num\_hidden\_layers & 2 \\
        \cline{2-3}
        & dropout rate & 0 \\
        \hline
        \end{tabular}
        \vspace*{-\baselineskip}
    \end{table}
    
    \begin{table}[h]
        \centering
        \caption{CQL hyper-parameters for simulation tasks meta policy training}
        \label{tab:meta_agent_sim_train_params}
        \medskip
        \begin{tabular}{| l | c |}
        \hline
        \textbf{Parameter} & \textbf{Value} \\
        \hline\hline
        batch size & 512 \\
        \hline
        cql\_alpha & 5 \\
        \hline
        cql\_target\_action\_gap & 0.8 \\
        \hline
        training steps & 2e6 \\
        \hline
        normalize observations & False \\
        \hline
        normalize rewards & False \\
        \hline
        q\_n\_hidden\_layers & 3 \\
        \hline
        policy\_lr & 0.0003 \\
        \hline
        qf\_lr & 0.0003 \\
        \hline
        observation\_dim & 12 \\
        \hline
        max\_steps\_per\_sub-episode & 24 \\
        \hline
        \end{tabular}
        \vspace*{-\baselineskip}
    \end{table}
    
    \begin{table}[h]
        \centering
        \caption{RLPD hyper-parameters for initial data collection in real robot tasks}
        \label{tab:single_robot_train_params}
        \medskip
        \begin{tabular}{| l | c |}
        \hline
        \textbf{Parameter} & \textbf{Value} \\
        \hline\hline
        learning starts & 300 \\
        \hline
        RLPD UTD & 4 \\
        \hline
        batch size & 256 \\
        \hline
        policy learning rate & 0.0003 \\
        \hline
        Qf learning rate & 0.001 \\
        \hline
        target update weight ($\tau$) & 0.0005 \\
        \hline
        steps per episode & 100 \\
        \hline
        observation dim & 19 \\
        \hline
        RLPD number of demos & 50 \\
        \hline
        num Qfs & 2 \\
        \hline
        $p_1$ (see Sec.~\ref{subsec:method_data_collection}) & 35 \\
        \hline
        \end{tabular}
        \vspace*{-\baselineskip}
    \end{table}

    \begin{table}[h]
        \centering
        \caption{VAE training hyper-parameters for training over real robot tasks dataset}
        \label{tab:vae_robot_train_params}
        \medskip
        \begin{tabular}{| l | l | c |}
        \hline
        \multicolumn{2}{|c|}{\textbf{Parameter}} & \textbf{Value} \\
        \hline\hline
        \multirow{7}{*}{General}
        & state\_embed\_dim & 32 \\
        \cline{2-3}
        & action\_embed\_dim & 16 \\
        \cline{2-3}
        & n\_latent\_categories (categorical VAE) & 8 \\
        \cline{2-3}
        & n\_latent\_classes (categorical VAE) & 4 \\
        \cline{2-3}
        & latent\_dim (Gaussian VAE) & 5 \\
        \cline{2-3}
        & $\beta_{\text{KL}}$ & 0.003 \\
        \cline{2-3}
        & batch size & 64 \\
        \hline
        \multirow{7}{*}{Encoder} 
        & reward\_embed\_dim & 16 \\
        \cline{2-3}
        & use\_state & True \\
        \cline{2-3}
        & use\_action & True \\
        \cline{2-3}
        & use\_reward & True \\
        \cline{2-3}
        & use\_next\_state & True \\
        \cline{2-3}
        & hidden\_dim & 128 \\
        \cline{2-3}
        & num\_gru\_layers & 1 \\
        \hline
        \multirow{5}{*}{Decoder} 
        & use\_state & True \\
        \cline{2-3}
        & use\_action & True \\
        \cline{2-3}
        & hidden\_dim & 128 \\
        \cline{2-3}
        & num\_hidden\_layers & 1 \\
        \cline{2-3}
        & dropout rate & 0.75 \\
        \hline
        \end{tabular}
        \vspace*{-\baselineskip}
    \end{table}
    
    \begin{table}[h]
        \centering
        \caption{CQL hyper-parameters for real robot tasks meta policy training}
        \label{tab:meta_agent_robot_train_params}
        \medskip
        \begin{tabular}{| l | c |}
        \hline
        \textbf{Parameter} & \textbf{Value} \\
        \hline\hline
        batch size & 512 \\
        \hline
        cql\_alpha & 5 \\
        \hline
        cql\_target\_action\_gap & 5 \\
        \hline
        training steps & 2e6 \\
        \hline
        normalize observations & False \\
        \hline
        normalize rewards & False \\
        \hline
        q\_n\_hidden\_layers & 3 \\
        \hline
        policy\_lr & 0.0003 \\
        \hline
        qf\_lr & 0.0003 \\
        \hline
        observation\_dim & 13 \\
        \hline
        max\_steps\_per\_sub-episode & 100 \\
        \hline
        \end{tabular}
        \vspace*{-\baselineskip}
    \end{table}

\end{document}